%% file: main.tex
\UseRawInputEncoding
\PassOptionsToPackage{table}{xcolor}
\documentclass[10pt,twocolumn,letterpaper]{article}
\usepackage[T1]{fontenc}

\usepackage[pagenumbers]{template_files/cvpr} %

\input{preamble}
\ifdefined\XeTeXrevision
  \usepackage{newunicodechar}
  \newunicodechar{’}{\textquoteright}
\fi
\renewcommand{\agent}[1]{{\color{black}#1}}

\definecolor{cvprblue}{rgb}{0.21,0.49,0.74}
\usepackage[breaklinks,colorlinks,allcolors=cvprblue]{hyperref}

\def\confName{CVPR}
\def\confYear{2027}

\title{PowerCAR: Power Diagrams for Convex Approximate Reconstruction}

\author{%
\agent{Aditya Vora*$^{1}$},
\agent{Maksim (Max) Vernikovskiy*$^{1}$},
\agent{Guangda Ji$^{1}$},\\
\agent{Andrea Tagliasacchi$^{1,2}$},
\agent{Shrisudhan Govindarajan$^{1}$},
\agent{Hao (Richard) Zhang$^{1}$}\\[.5em]
\agent{$^{1}$Simon Fraser University},
\agent{$^{2}$University of Toronto},
\agent{$^{*}$equal contributions}\\[.5em]
\agent{\href{https://power-car.github.io/}{\nolinkurl{power-car.github.io}}}
\vspace{-1em}
}

\begin{document}
\maketitle
\input{fig/teaser/teaser}

\input{sec/0_abstract}
\input{fig/method_anatomy/method_anatomy}
\input{sec/1_intro}
\input{sec/2_rel_work}
\input{sec/3_method}
\begin{figure}[t]
    \centering
    \input{fig/qual_fixed_budget/qual_fixed_budget}
\end{figure}
\input{tab/fixed-granularity}
\setcounter{topnumber}{1}
\input{sec/4_exp}
\FloatBarrier
\input{sec/6_conclusion}

\iftoggle{cvprfinal}{%
\section*{\agent{Acknowledgments}}
We thank Danielle Alek for her help with the instructional video attached with this paper. This project is funded in part by NSERC Discover Grant RGPIN-2026-07641.
}{}

\section*{\at{LLM Usage Statement}}
We used Codex (OpenAI) to refine the language, clarity, and organization of author-written text, including the related work section. Its involvement in code and figures was strictly limited to editing and improving material created by the authors. No large language models were used to generate research ideas, hypotheses, claims, or conclusions. The authors have reviewed and verified all AI-assisted outputs and take full responsibility for the paper’s content.

{
    \small
    \bibliographystyle{template_files/ieeenat_fullname}
    \bibliography{main}
    
}

\input{sec/X_suppl}

\end{document}

%% file: preamble.tex
\usepackage[utf8]{inputenc}
\usepackage{cuted} %
\usepackage{dsfont} %

\usepackage{currfile} %

\usepackage{caption} %
\newcommand{\at}[1]{{\color{black}#1}}

\newcommand{\agent}[1]{{\color[rgb]{.75,.4,.4}#1}}
\AtBeginDocument{%
  \pdfstringdefDisableCommands{%
    \def\at#1{#1}%
    \def\agent#1{#1}%
  }%
}

\usepackage{xspace}
\newcommand{\SupplementaryMaterial}{{\color[rgb]{0,0,0}supplementary material}\xspace}

\makeatletter
\patchcmd{\NAT@citexnum}
  {{\reset@font\bfseries?}}
  {{\reset@font\bfseries\textcolor{red}{\detokenize\expandafter{\@citeb}}}\ignorespaces}
  {}
  {\PackageWarning{preamble}{Could not patch natbib's undefined-citation output}}
\makeatother
\renewcommand{\paragraph}[1]{\vspace{.25em}\noindent\textbf{#1.}}

\usepackage{soul}
\setul{0.2ex}{0.1ex}
\setuldepth{foobar}

\usepackage{color}
\usepackage{graphicx}
\usepackage[percent]{overpic}
\usepackage{mwe} %
\usepackage{booktabs}
\usepackage{amsmath}
\usepackage{siunitx} %
\usepackage{amssymb}
\usepackage{array}
\usepackage{enumitem}
\usepackage{gensymb}
\usepackage{float}
\usepackage{multirow}
\usepackage[ruled]{algorithm2e} %
\usepackage[table]{xcolor}%
\usepackage{wrapfig}
\usepackage{placeins}
\usepackage{afterpage} %

\definecolor{green}{rgb}{0, 0.5, 0}
\definecolor{orange}{rgb}{0.8, 0.6, 0.2}
\definecolor{red}{rgb}{1.0, 0.0, 0.0}
\definecolor{teal}{rgb}{0.0, 0.4, 0.4}
\definecolor{purple}{rgb}{0.65,0,0.65}
\definecolor{saffron}{rgb}{0.95,0.75,0.2}
\definecolor{turquoise}{rgb}{0.0,0.5,0.5}
\definecolor{black}{rgb}{0.0, 0.0, 0.0}
\definecolor{gray}{rgb}{0.5, 0.5, 0.5}

\newcommand{\anv}[1]{{\color{black}#1}}

\newcommand{\site}[1]{\mathbf{p}_{#1}}                 %
\newcommand{\weight}[1]{w_{#1}}                        %
\newcommand{\pdist}[2]{\pi_{#1}(#2)}                   %
\newcommand{\pcell}[1]{C_{#1}}                         %
\newcommand{\query}{\mathbf{x}}                        %
\newcommand{\anchor}{\mathbf{a}}                       %
\newcommand{\Min}{M_{\text{int}}}                       %
\newcommand{\Mout}{M_{\text{ext}}}                     %
\newcommand{\Kin}{K_{\text{int}}}                       %
\newcommand{\Kout}{K_{\text{ext}}}                     %
\newcommand{\Nin}{\mathcal{N}_{\text{int}}}                  %
\newcommand{\Nout}{\mathcal{N}_{\text{ext}}}                %
\newcommand{\Lrecon}{\mathcal{L}_{\text{recon}}}

\newcommand{\Ldecomp}{\mathcal{L}_{\text{decomp}}}

\definecolor{rankgold}{RGB}{255,191,0}
\definecolor{ranksilver}{RGB}{160,160,160}
\definecolor{rankbronze}{RGB}{184,115,51}
\newcommand{\rankmedal}[1]{%
  \textcolor{#1}{\raisebox{0.05ex}{\scalebox{1.4}{$\bullet$}}}%
}
\newcommand{\rankslot}[1]{\makebox[1.05em][l]{\hspace{0.12em}#1}}
\newcommand{\rankplain}[1]{#1\rankslot{}}
\newcommand{\rankone}[1]{#1\rankslot{\rankmedal{rankgold}}} %
\newcommand{\ranktwo}[1]{#1\rankslot{\rankmedal{ranksilver}}}
\newcommand{\rankthree}[1]{#1\rankslot{\rankmedal{rankbronze}}}

%% file: fig/teaser/teaser.tex
\begin{strip}
\vspace{-4em}
\centering
\noindent\begin{minipage}{\linewidth}%
  \centering
  \begin{minipage}[c]{.478\linewidth}%
    \centering
    \begin{overpic}[width=\linewidth]{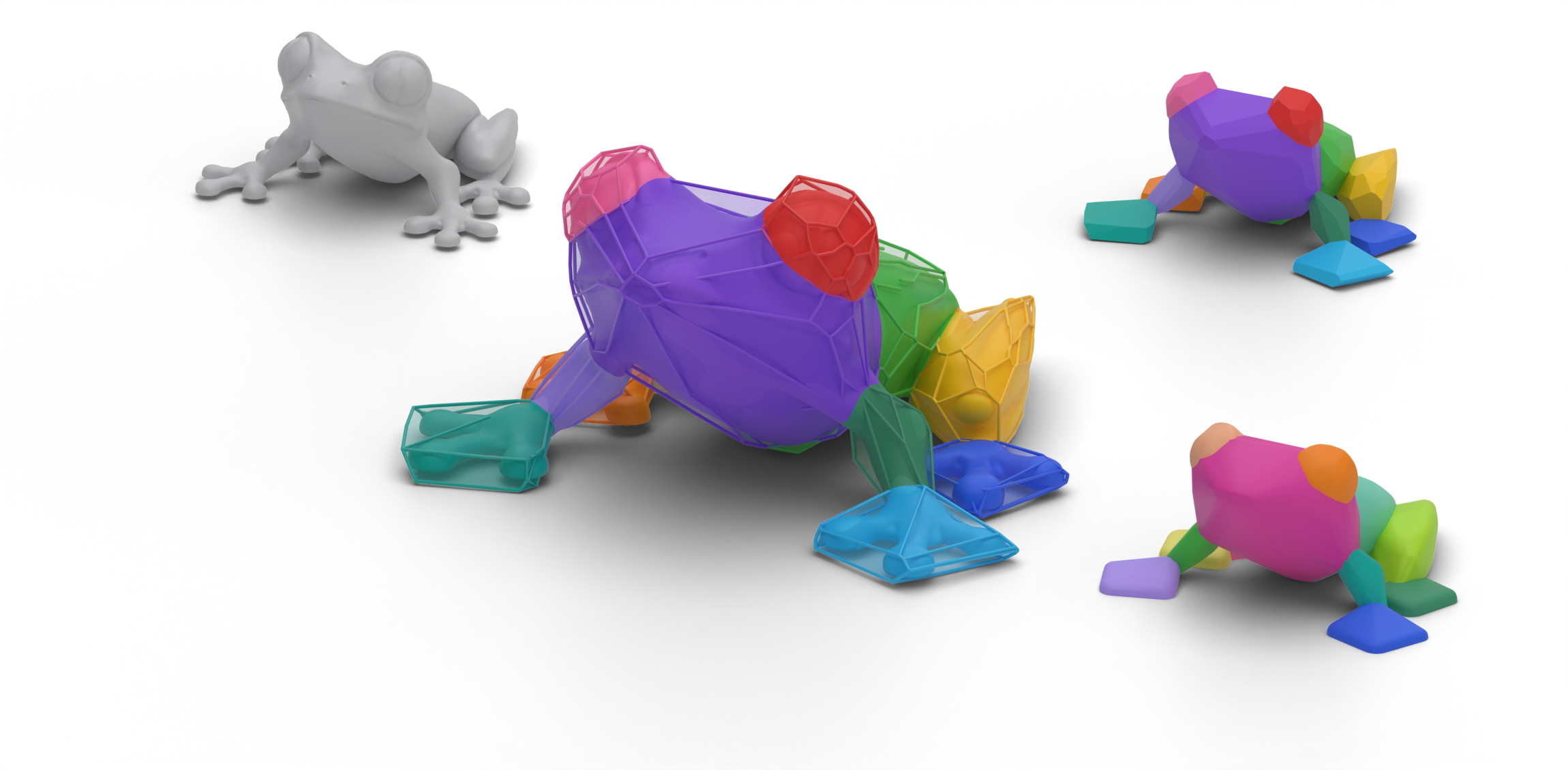}
      \put(23.1,31.3){\makebox(0,0)[t]{\footnotesize Input shape}}%
      \put(46.9, 9.0){\makebox(0,0)[t]{\footnotesize Power diagram}}%
      \put(79.7,29.0){\makebox(0,0)[t]{\footnotesize PowerCAR}}%
      \put(81.5, 6.8){\makebox(0,0)[t]{\footnotesize PowerACD}}%
    \end{overpic}
  \end{minipage}%
  \hspace{-.07\linewidth}%
  \begin{minipage}[c]{.592\linewidth}%
    \centering
    \includegraphics[width=\linewidth]{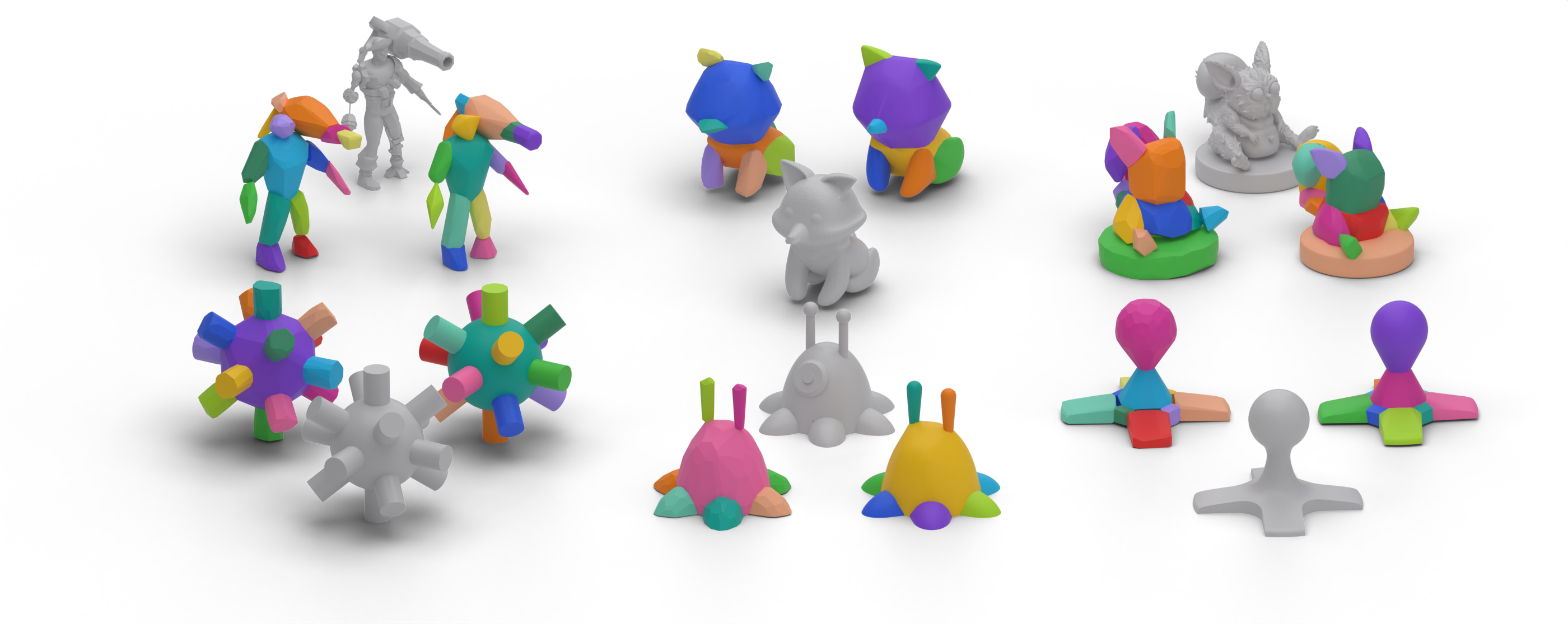}
  \end{minipage}%
\end{minipage}
\par
\captionsetup{hypcap=false}
\captionof{figure}{%
\textbf{Convex Approximate Reconstruction (CAR) through Power Diagrams} --
A single feed-forward prediction turns an input shape~(the gray frog) into a 3D \emph{power diagram} whose \emph{convex, non-overlapping} cells tile it. Each surface patch is painted in the color of its respective cell.
The cells as solids give a \emph{convex approximate reconstruction}~(PowerCAR) of the shape, while computing the convex hull of the input vertices grouped by nearest CAR faces yields an \emph{approximate convex decomposition}~(PowerACD) that fully covers the input.
Power diagrams, unlike Voronoi, let large and small cells sit side by side, such as the frog's feet beside its body.
(right) Six additional results produced from the same network, each a triplet with the CAR~(left) and ACD~(right) flanking the gray input shape.
The piece count adapts to shapes ranging from boxy CAD-like objects to organic characters with thin protrusions, without retraining or per-shape tuning.}%
\captionsetup{hypcap=true}
\label{fig:\currfilebase}%
\end{strip}

%% file: sec/0_abstract.tex
\begingroup
\patchcmd{\abstract}{\vspace*{12pt}}{\vspace*{3pt}}{}{\PackageError{PowerCAR}{Could not adjust abstract heading spacing}{Check the abstract definition in cvpr.sty.}}
\begin{abstract}
\at{We introduce PowerCAR, a learning-based method for convex approximate reconstruction~(CAR) that represents 3D shapes as sets of non-overlapping convex pieces.}
Whereas approximate convex decomposition favors coverage but permits overlap, PowerCAR guarantees non-overlap through the convex cells of a power diagram.
We train a feed-forward network without ground-truth decompositions, balancing reconstruction accuracy and compactness through two self-supervised losses.
A reconstruction loss fits the shape, while a partition loss merges pieces to reduce their number.
The number of pieces adapts to each shape rather than being fixed in advance.
When coverage takes priority, the same prediction yields PowerACD, covering every input vertex without retraining.
\at{Across three benchmarks, PowerCAR achieves lower concavity than optimization-based ACD, learned ACD, and convex reconstruction baselines at fixed granularity, with lower reconstruction error on two.}
PowerCAR computes convex pieces one to two orders of magnitude faster than optimization-based ACD and learned ACD, while PowerACD is faster than all ACD baselines.
\end{abstract}
\endgroup

%% file: fig/method_anatomy/method_anatomy.tex
\begin{figure*}[t]
    \centering
    \begin{overpic}[width=\linewidth,percent]{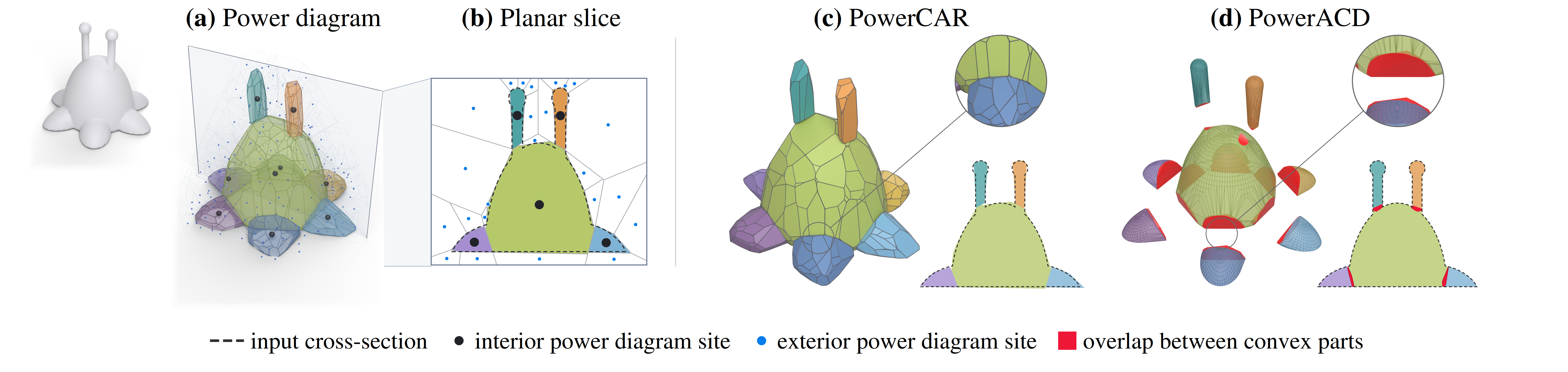}
    \end{overpic}
    \par\smallskip
    \definecolor{legendink}{HTML}{222222}
    \definecolor{legendoverlap}{HTML}{E3242B}
    \footnotesize
    \caption{%
    \textbf{Anatomy of PowerCAR/PowerACD} --
    Given an input shape (top left), (a) our network predicts a power diagram whose interior cells are convex by construction and tile the interior of the shape.
    (b) A planar slice through both antennae exposes the internal structure of the diagram, where each 3D cell intersects the plane in a convex 2D cell.
    (c) The interior cells form PowerCAR: convex parts that meet face to face without overlapping, as the inset at the junction between the dome and the front foot shows. A close look at the planar cross section of PowerCAR shows that while reconstruction quality is robust, some input verticies are not covered
    (d) PowerACD takes the convex hull of the input vertices grouped by their nearest PowerCAR face; it covers the entire input, but its hulls overlap at the junctions~(red).
     }
    \label{fig:\currfilebase}
\end{figure*}

%% file: sec/1_intro.tex
\section{Introduction}
\label{sec:intro}

Convexes are ubiquitous in physical simulation. 
Collision detection and contact resolution rely on fast routines such as GJK that apply only to convex sets~\cite{gilbert1988gjk}. 
Therefore, general 3D shapes in games, robotics, and physics engines are often presented by a small set of convex pieces, where two properties of this set govern how faithfully and efficiently the shape is simulated. 
The first is \emph{coverage}: wherever the pieces leave the shape uncovered, contacts are missed and other objects can penetrate it. 
The second is \emph{non-overlap}: where pieces overlap, a single contact region is reported several times, producing duplicate contacts that slow down the solver, while the overlapping volume is double-counted in mass and inertia.
Fracture and finite-element simulation further require a true partition of the solid~\cite{muller2013fracture,wicke2007fem}.

Securing both properties while matching a shape exactly requires an exact decomposition, which yields impractically many convexes~\cite{chazelle1984convex,lien2007acd}. 
In practice, the shape is always approximated.
\emph{Approximate convex decomposition} (ACD)~\cite{lien2007acd}, with V-HACD~\cite{mamou2016vhacd} and CoACD~\cite{wei2022approximate} as de facto tools and recent learned variants~\cite{learningconvexdecomp2026}, preserves coverage. 
ACD splits the shape into nearly convex parts, whose convex hulls cover the parts but can overlap. 
Beyond coverage and non-overlap, simulation cost grows with the number of pieces and their face counts, hence a desirable decomposition must be both accurate and \emph{compact.} 

We introduce a learned approach to convex shape approximation with \emph{non-overlapping} pieces that achieves both accuracy and compactness.
Whereas ACD focuses on coverage, we solve a different problem, \emph{convex approximate reconstruction} (CAR), which seeks a close approximation of a 3D shape that is exactly partitioned into precisely convex pieces, while coverage, like accuracy, holds approximately.
Specifically, our convex pieces are the interior cells of a \emph{power diagram} constructed from a set of learned weighted sites; see \cref{fig:method_anatomy}(a).
Power diagrams suit this task well as their cells are convex and tile space by construction, and, unlike in Voronoi diagrams, their weights shift faces independently of site positions, letting a few large cells sit next to small ones~(\cref{fig:teaser}), as a compact decomposition requires.
We call our method PowerCAR. 
Since convexity and non-overlap are guaranteed, learning focuses entirely on accuracy and compactness, and training is self-supervised, without any ground-truth decompositions.

\input{fig/method_overview/method_overview}

As shown in \Cref{fig:method_overview}, given a point-sampled shape, PowerCAR \emph{refines} an initial set of interior and exterior seed sites for the power diagram into their final positions and weights.
The sites are learned with two losses.
The \emph{reconstruction loss} regresses \anv{an approximate} signed distance function (SDF) that we express in closed form through the \anv{faces} between nearby interior and exterior sites, making it differentiable without constructing the power diagram during training.
The \emph{partition loss}  controls how the shape interior is partitioned: it softly assigns surface anchor points to interior sites and pulls together every pair of sites whose connecting segment lies inside the shape.
This criterion follows the classical definition of convexity, but unlike prior work that relies on it to make parts convex~\cite{learningconvexdecomp2026}, we design our loss with it purely to \textit{reduce} the number of pieces, since our pieces are convex by construction.

Determining the proper number of pieces for each shape is challenging, since it is a discrete, non-differentiable quantity.
In PowerCAR, this number is governed by the interplay of the two losses.
Our key observation is that power diagrams allow it to change smoothly.
Specifically, a cell shrinks continuously as the weights of its neighbors grow, until it becomes empty.
The partition loss lets a few sites own large convex regions while the remaining cells become empty, until a single convex cell can no longer fit the shape without increasing the reconstruction error more than it gains in compactness.
The number of pieces is then simply the number of interior sites whose cells are nonempty.
This number is not fixed in advance but emerges per shape from the balance between accuracy and compactness.

Once trained, PowerCAR needs no per-shape optimization, clustering, or hull computation: one forward pass and an exact power diagram computation yield the final decomposition; see \cref{fig:method_anatomy}(c).
When coverage matters more, a simple post-processing step turns this prediction into an ACD, PowerACD, without retraining; see \cref{fig:method_anatomy}(d).
PowerACD covers every input vertex at the cost of the exact non-overlap that PowerCAR guarantees, so a single network serves both sides of the trade-off.

We evaluate our methods on V-HACD, PartObjaverse-Tiny, and Thingi10K against optimization-based ACD, learned ACD (LCD), and convex reconstruction methods. 
PowerCAR is the overall winner: at a fixed part granularity, it attains the lowest concavity on all three datasets and the lowest reconstruction error on two. 
PowerACD ranks second, outperforming all baselines in concavity.
Compactness, however, is only meaningful together with accuracy: a single convex hull is maximally compact, but far too coarse to be useful in simulation.
At matched concavity, PowerACD uses fewer parts than every ACD baseline while also achieving a lower reconstruction error.
Likewise, PowerCAR uses fewer parts and fewer polygons than the convex reconstruction baselines, again with a lower reconstruction error.
PowerCAR is one to two orders of magnitude faster than optimization-based ACD and LCD, PowerACD is faster than all ACD baselines, and PowerCAR convexes yield a 4.5$\times$ faster simulation step than LCD; see~\SupplementaryMaterial.

%% file: fig/method_overview/method_overview.tex
\begin{figure*}[t]
    \centering
    \raisebox{7mm}{%
    \hfill
    \begin{overpic}[width=.97\linewidth,percent]{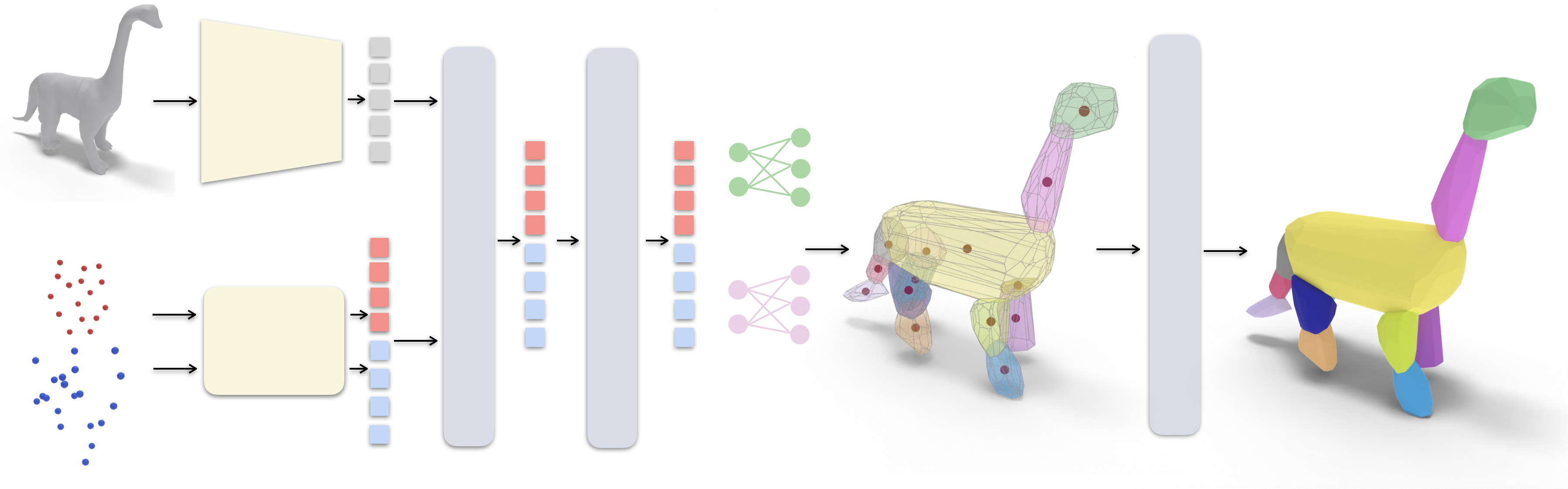}
        \put(5.6,18.2){\makebox(0,0){\small\rmfamily\textcolor{black}{Input Shape}}}
        \put(5.6,16.2){\makebox(0,0){\scriptsize\rmfamily\textcolor{black}{Mesh, Point Cloud}}}
        \put(5.0,-2.0){\makebox(0,0){\small\rmfamily\shortstack{\textcolor{black}{Random \textcolor{red}{Interior}}\\\textcolor{black}{and \textcolor{blue!60}{Exterior} Sites}}}}
        \put(17.3,24.8){\makebox(0,0){\scriptsize\rmfamily\shortstack{\textcolor{black}{LitePT}\\\textcolor{black}{Encoder}}}}
        \put(17.5,9.5){\makebox(0,0){\scriptsize\rmfamily\shortstack{\textcolor{black}{Positional}\\\textcolor{black}{Encoding}}}}
        \put(26.5,26.4){\makebox(0,0){\scriptsize\textcolor{black}{$K,V$}}}
        \put(26.5,11.3){\makebox(0,0){\scriptsize\textcolor{black}{$Q$}}}
        \put(29.9,29.4){\makebox(0,0){\scriptsize\textcolor{black}{$\times N_c$}}}
        \put(39.0,29.4){\makebox(0,0){\scriptsize\textcolor{black}{$\times N_s$}}}
        \put(29.9,15.45){\makebox(0,0){\rotatebox{-90}{\scriptsize\rmfamily\textcolor{black}{CA Layers}}}}
        \put(39.0,15.35){\makebox(0,0){\rotatebox{-90}{\scriptsize\rmfamily\textcolor{black}{SA Layers}}}}
        \put(49.05,23.9){\makebox(0,0){\scriptsize\rmfamily\textcolor{black}{Site Predictor}}}
        \put(49.05,6.5){\makebox(0,0){\scriptsize\rmfamily\shortstack{\textcolor{black}{Weight}\\\textcolor{black}{Predictor}}}}
        \put(74.95,16.25){\makebox(0,0){\rotatebox{-90}{\scriptsize\rmfamily\textcolor{black}{Surface Extraction}}}}
        \put(34.45,-2.0){\makebox(0,0){\small\rmfamily\textcolor{black}{PowerCAR Decoder}}}
        \put(60.75,-2.0){\makebox(0,0){\small\rmfamily\textcolor{black}{Power Diagram}}}
        \put(88.75,-2.0){\makebox(0,0){\small\rmfamily\textcolor{black}{Output Convexes}}}
    \end{overpic}%
    }
    \caption{%
    \textbf{Method overview} --
    \at{Our network takes a point cloud sampled from the shape and a set of sampled random sites; see~\Cref{subsec:implementation} for details.}
    A LitePT encoder maps the point cloud to shape tokens (keys and values), while the sampled sites are tokenized into queries.
    The PowerCAR decoder applies cross-attention between site queries and shape tokens to learn the shape details, followed by self-attention layers that refine the sites.
    Prediction heads then regress site positions and weights, which define the power diagram.
    The nonempty interior cells yield the final convex parts, while the faces between interior and exterior cells form the reconstructed surface.
    }
    \label{fig:method_overview}
\end{figure*}

%% file: sec/2_rel_work.tex
\section{Related work}
\label{sec:related_work}

\paragraph{Convex reconstruction}
Convex reconstruction predicts or fits convex primitives whose union approximates a target shape.
Cuboid~\cite{tulsiani2017learning,zou2017prnn,sun2019cuboid,yang2021cuboid} and superquadric methods~\cite{paschalidou2019superquadrics,paschalidou2020hierarchical,fedele2025superdec,monnier2023blocks,liu2023marching,wang2025lightsq} learn or fit primitive assemblies, restricting superquadric parameters to convex shapes.
CvxNet~\cite{deng2020cvxnet} and BSP-Net~\cite{chen2020bsp} learn plane-based convex primitives, while Marching Differentiable Support Functions~\cite{park2025support} fits smooth convex bodies.
None of these guarantees disjoint interiors.
Other abstractions relax convexity, using swept volumes~\cite{zhao2024sweepnet}, SuperFrusta~\cite{ganeshan2025superfrusta}, local neural radiance fields~\cite{tertikas2023partaware}, or Gaussians released from superquadric surfaces~\cite{gao2025hybrid}.
In contrast, PowerCAR maps a point-sampled shape to a power diagram whose interior cells are disjoint convex parts by construction.

\paragraph{Approximate convex decomposition}
Convex pieces enable efficient collision and distance queries~\cite{gilbert1988gjk,bergen1999gjk,mirtich1998vclip}, serve in deformable simulation as finite elements that can be split by planes without tetrahedral remeshing~\cite{wicke2007fem}, and preserve convexity under cuts during fracture~\cite{muller2013fracture}.
Navigation-driven decomposition~\cite{andrews2024navigation} builds convex colliders that preserve traversable space, and convex parts supply labels for learning point-cloud features~\cite{gadelha2020label} and simple regions for skeleton extraction~\cite{lien2006skeleton}.
Exact decomposition~\cite{chazelle1984convex,orourke1983decomposition,bajaj1992convex,chazelle1997strategies,bajaj1996splitting,hershberger1998erased,joe1994tetrahedral} can require many parts~\cite{lien2007acd}, and minimizing their number is NP-hard~\cite{chazelle1984convex}.
Approximate convex decomposition (ACD)~\cite{lien2007acd} makes convex decomposition more tractable by partitioning the shape into parts that are \emph{close} to convex, as scored by a concavity measure based on the boundary~\cite{lien2007acd,ghosh2013relative,liu2016ridge,mamou2009hacd}, the volume~\cite{mamou2016vhacd,attene2008hierarchical,thul2018animated}, or visibility~\cite{liu2010convex,ren2011nearconvex}, and replacing each part by its convex hull.

V-HACD~\cite{mamou2016vhacd} voxelizes the shape and splits it recursively with planes that lower a volumetric concavity.
CoACD~\cite{wei2022approximate} cuts the mesh using planes with a collision-aware concavity and Monte Carlo tree search.
CuACD~\cite{shi2026cuacd} implements a fully GPU-resident pipeline, while VisACD~\cite{fokin2026visacd} accelerates visibility computation on the GPU to evaluate its visibility-based concavity.
All of these methods repeat the search for cuts for every shape, whereas learning-based methods partition the supplied geometry and take a convex hull of each region.
RL-ACD~\cite{luo2025rlacd} learns a policy for choosing cuts, and LCD~\cite{learningconvexdecomp2026} clusters a feature field learned with convexity-based supervision into regions whose hulls may overlap.
Related segmentation methods~\cite{sharma2022prifit,liu2025partfield,yang2025genanalysis} do not enforce convexity of their output segments.
PowerCAR also yields an ACD via the convex hull of the vertices assigned to each cell~(\cref{sec:inference}).

\paragraph{Power diagrams}
Voronoi and power diagrams~\cite{aurenhammer1987power} divide space into cells that are convex and cannot overlap.
In surface reconstruction and meshing, the faces between inside and outside cells form the surface~\cite{amenta2001power,abdelkader2020vorocrust,maruani2023voromesh,lu2025vorolight}.
Other uses include segmentation and partitioning~\cite{simari2009multiobjective,xin2016centroidal}, fracture~\cite{muller2013fracture},
simulation~\cite{numerow2024differentiable}, and rendering~\cite{govindarajan2025radiantfoam, govindarajan2026powerfoam}.
Whereas reconstruction and rendering rely on many small cells to capture fine detail, PowerCAR predicts only a few cells, each interior cell approximating one convex part.

%% file: sec/3_method.tex
\section{Method}
\label{method}
To achieve our goal of a non-overlapping \textit{convex approximate reconstruction}, we need parts that are convex and tile the shape without gaps or overlaps. 
Power diagrams provide exactly this structure; they arise as the solution of semi-discrete optimal transport with a quadratic cost~\citep{aurenhammer1998minkowski}, which we use as motivation rather than as a claim of optimality.
Our network learns which instance of this structure decomposes the shape well by predicting the sites and weights under reconstruction and partition objectives~(\cref{sec:training_objectives}).
Intersecting the cells with the shape gives an exact partition, but for a non-convex shape its parts are in general not convex, so we instead bound the diagram with sites placed outside the shape, which gives our representation, PowerCAR, in which every part is a full convex cell. 
Both properties required for our goal then hold \emph{by construction}, rather than through penalty terms or thresholds: every cell is \ul{convex}, being an intersection of half-spaces, and the cells \ul{partition} the bounded domain, covering it without gaps or overlaps.
We also show that our learned PowerCAR can perform ACD without any modification to the training objectives; see~\Cref{sec:inference}.

\subsection{Shape representation: power diagrams}
\label{sec:shape_representation}

A \emph{power diagram} partitions space into cells according to a set of $M$ weighted sites $\{(\site{k}, \weight{k})\}_{k=1}^{M}$, where $\site{k} \in \mathbb{R}^3$ is the site position and $\weight{k} {\ge} 0$ its weight.
The \emph{power distance} from a point $\query$ to site $k$ combines the squared Euclidean distance with the site's weight:
\begin{equation}
    \pdist{k}{\query} = \left\Vert \query - \site{k} \right\Vert^2 - \weight{k} .
\end{equation}
The power cell of site $k$ is the set of points whose power distance to $k$ does not exceed that to any other site:
\begin{equation}
    \pcell{k} = \{\query : \pdist{k}{\query} \le \pdist{j}{\query}\ \forall j\}.
\end{equation}
We predict $\Min$ \emph{interior} sites inside the shape, whose cells cover its volume, and $\Mout$ \emph{exterior} sites outside it, whose cells partition the surrounding space.
The \textit{reconstructed surface} is then defined implicitly as the set of power faces that \ul{separate} an interior cell from an exterior cell~\cite{govindarajan2025radiantfoam}.

\subsection{Site prediction network}
\label{sec:site_prediction_network}
Given an input point cloud, our network predicts the positions \textit{and} weights of the (interior/exterior) sites that define the power diagram; see~\Cref{fig:method_overview}.
We start with an initial  set of seed sites $\{\site{k}^{0}\}$, and refine them with a transformer conditioned on features extracted from the point cloud by a LitePT triplane/token encoder~\cite{yue2026litept}. 
Within the transformer, cross-attention layers let each site attend to the point cloud features, grounding its position and weight in the input geometry.
\at{Self-attention layers then allow the sites to exchange information with one another, so that the final predictions account for the relationships between neighboring sites; see~\Cref{fig:method_overview}.}
A final linear head outputs a position offset $\Delta \site{k}$ and a weight logit $h_k$, from which the final site parameters are obtained as
\begin{equation}
    \site{k} = \site{k}^{0} + \Delta \site{k}, \qquad
    \weight{k} = \operatorname{softplus}(h_k).
    \label{eq:network_output}
\end{equation}
The softplus ensures that weights remain non-negative. 
The interior/exterior assignment of each site is fixed by construction, so the network only needs to place and size the sites rather than classify them.

\input{fig/method_recon_loss/method_recon_loss}

\subsection{Training objectives}
\label{sec:training_objectives}
We use two objectives to train our representation: a \textit{reconstruction} and \textit{partition} loss. 

\paragraph{Reconstruction loss}
The reconstruction loss fits the boundary between the interior and exterior cells to the reference surface.
To this end, we compute an approximate signed distance field~(SDF) of the power diagram, negative inside and positive outside, and compare it with the ground-truth field.
The SDF at a query point $\query$ is determined by the face between an interior and an exterior cell that forms the surface closest to $\query$~\cite{maruani2023voromesh}.
To find it, we map $\query$ to its anchor $\anchor$, the closest point on the input surface, and look for the face closest to $\anchor$.

Computing the face closest to $\anchor$ is problematic for two reasons: finding it requires \textit{building} the complete power diagram at every training step, which is too expensive, and using only this single face yields very sparse gradients, as only one pair of sites is updated per query point~\citep{deng2020cvxnet}.
Instead, we keep the $\Kin$~($<\Min$) interior sites and the $\Kout$~($<\Mout$) exterior sites with the smallest power distance to $\anchor$, whose indices we denote by $\Nin(\anchor)$ and $\Nout(\anchor)$, respectively.
Every interior/exterior pair from these sets, highlighted in~\Cref{fig:method_recon_loss}(a), defines a candidate face.
We then combine all candidates with a soft signed distance, rather than selecting a single face, which ``spreads'' the gradient over many sites.

\input{fig/method_decomposition_loss/method_decomposition_loss}
For each candidate pair, the supporting plane of an interior site $i$ and an exterior site $j$ is the set $\{y : \pdist{i}{y} = \pdist{j}{y}\}$ of points with the same power distance to both sites, and the signed distance from $\query$ to this plane is
\begin{equation}
    d_{ij}(\query) = \frac{\pdist{i}{\query} - \pdist{j}{\query}}{2\left\Vert \site{j} - \site{i} \right\Vert},
\end{equation}
which is negative on the side of the interior site $i$, positive on the side of the exterior site $j$, and zero on the plane.
Given these candidate faces, we follow the parameterization of CvxNet~\citep{deng2020cvxnet} to obtain the approximate soft signed distance $f(\query)$ of the query point $\query$ with respect to the predicted PowerCAR representation:
\begin{align}
    f_i(\query) &= \frac{1}{\beta}\log \sum_{j \in \Nout(\anchor)} \exp\big(\beta\, d_{ij}(\query)\big), \\
    f(\query) &= -\frac{1}{\beta}\log \sum_{i \in \Nin(\anchor)} \exp\big(-\beta\, f_i(\query)\big),
\end{align}
where $f_i(\cdot)$ is the approximate soft signed distance to the cell of the interior site $i$ and $f(\cdot)$ the approximate soft signed distance to the interior region, which is the field we predict.
For large $\beta$ they approach the hard maximum and minimum, while distributing the gradient over all faces and cells for small $\beta$.
\Cref{fig:method_recon_loss}(b) shows the resulting field $f$: its zero level set is the \emph{soft surface}, which reproduces the hard surface as $\beta$ approaches infinity.
Its isolines show how the field varies across the scene, staying smooth at the step where the hard surface turns a corner.
We supervise $f$ with the ground-truth signed distance $f_{\text{gt}}$ at query points $\query$ sampled around the surface:
\begin{equation}
    \Lrecon = \mathbb{E}_{\query} \big[ (f(\query) - f_{\text{gt}}(\query))^2 \big].
    \label{eq:rec}
\end{equation}

\paragraph{Partition loss}
The reconstruction loss does not tell the model how to group the interior into parts, whereas our goal is to represent every convex region of the shape by a single cell, and to separate concave regions into different cells.
To supervise this, we sample random pairs of anchor points $(\anchor_i, \anchor_j)$ on the surface of the reference mesh, and use the \textit{chord} between them to decide whether they may ``share'' a cell.
Let $\sigma_{ij}$ be the maximum ground-truth signed distance over points sampled along the chord.
If $\sigma_{ij} {\le} 0$, the chord lies entirely inside the shape and we call the pair \emph{internal}, and if $\sigma_{ij} {>} 0$, the chord leaves the shape and we call the pair \emph{external}.
\input{fig/method_car_acd/method_car_acd}

\at{Both anchors of an internal pair should belong to the same convex part, but the anchors of an external pair cannot, since a convex part that contains both anchors also contains the chord, which lies partly outside of the shape; see~\Cref{fig:method_decomposition_loss}.}
To make this differentiable, we softly assign every anchor to the interior sites with a soft power diagram,
\begin{equation}
    s_k(\anchor) = \operatorname{softmax}_k\!\left(-\pdist{k}{\anchor} / \tau\right),
    \label{eq:soft_prob_decomp}
\end{equation}
where $\pdist{k}{\anchor}$ is the power distance from $\anchor$ to interior site $k$~(\cref{sec:shape_representation}), and the temperature $\tau$ controls how sharp the assignment is, with the hard power diagram recovered as $\tau {\to} 0$.
We stack the entries $s_k(\anchor)$ into the vector $\mathbf{s}(\anchor)$, so that the inner product $p_{ij} {=} \langle \mathbf{s}(\anchor_i), \mathbf{s}(\anchor_j) \rangle {=} \sum_k s_k(\anchor_i)\, s_k(\anchor_j)$ is the probability that both anchors fall into the same cell.
The partition loss pulls this probability towards one for internal pairs and towards zero for external pairs:
\begin{equation}
\begin{aligned}
    \Ldecomp &= \sum_{(i,j)} \Big( \mathds{1}[\sigma_{ij} \le 0]\,\alpha_{ij}\,\big(1 - p_{ij}\big) \\
    &\qquad\quad + \mathds{1}[\sigma_{ij} > 0]\,\alpha_{ij}\,p_{ij} \Big),
\end{aligned}
    \label{eq:decomp}
\end{equation}
where the sum runs over all sampled pairs.
The weight $\alpha_{ij}$ equals one for internal pairs and the severity $\sigma_{ij}$ for external pairs: the further the chord leaves the shape, the more certain it is that the anchors belong to different parts, and the more strongly a high inner product is penalized.

\paragraph{Training loss}
The full training loss is a weighted sum of the reconstruction and partition terms:
\begin{equation}
    \mathcal{L} = \lambda_1 \Lrecon
        + \lambda_2 \Ldecomp ,
        \label{eq: loss}
\end{equation}

\subsection{Inference procedure}
\label{sec:inference}
Once trained, PowerCAR supports inference for \ul{both} CAR and ACD from the same predictions; see~\Cref{fig:method_car_acd}.

\paragraph{CAR}
Given an input mesh, we initialize the interior sites by sampling random points inside the mesh and selecting $\Kin$ of them using farthest point sampling.
We initialize the exterior sites by sampling $\Kout$ random points outside the mesh.
These sites serve as the input queries to our transformer, which also receives LitePT features of a point cloud sampled from the mesh surface.
\at{From the transformer output, we compute the final site positions and weights following \cref{eq:network_output}.}
We then build the power diagram from the predicted sites and retain every nonempty interior cell as one part of the decomposition.

\paragraph{Approximate Convex Decomposition (ACD)}
For approximate convex decomposition, we start from the power cells of the interior sites obtained as described above.
We assign each vertex of the input mesh to the interior cell that owns its closest surface face, that is, the face between an interior and an exterior cell.
For each interior cell, we then take the convex hull of its assigned vertices, which yields the parts of our approximate convex decomposition.

\paragraph{Adaptive granularity}
Since our network predicts the positions and weights for a given number of interior and exterior sites, nothing restricts it to a fixed number of parts.
Sampling a different value of $\Kin$ for each input mesh during training lets us control the part granularity at test time (see \SupplementaryMaterial for further analysis).

%% file: fig/method_recon_loss/method_recon_loss.tex
\begin{figure}[t]
    \centering
    \begingroup
    \definecolor{reconlabel}{HTML}{263340}
    \newcommand{\reconlabel}[3]{\put(#1,#2){\makebox(0,0){\footnotesize\color{reconlabel}$#3$}}}
    \begin{overpic}[width=\linewidth,percent]{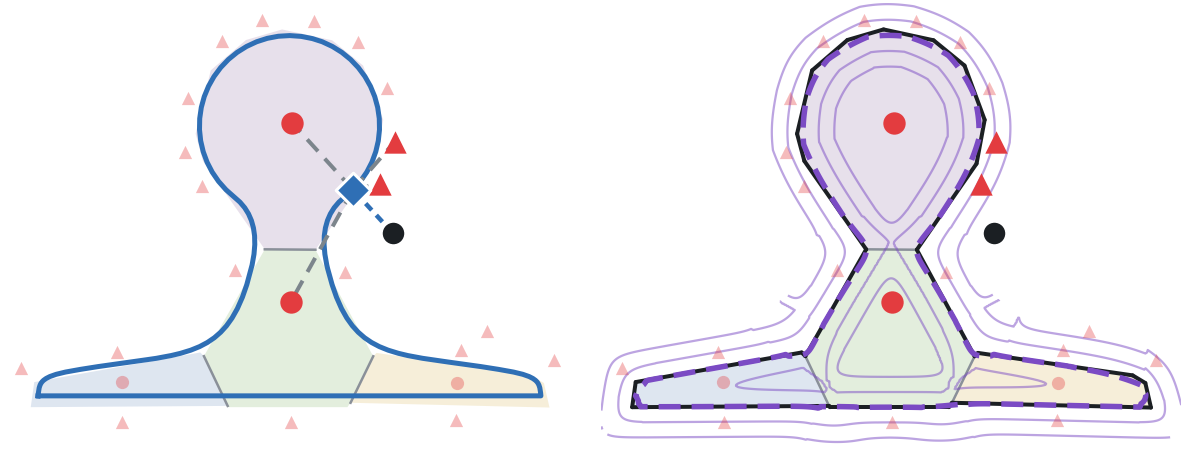}
        \reconlabel{22.0}{27.9}{\mathrm{i}_1}
        \reconlabel{21.9}{12.8}{\mathrm{i}_2}
        \reconlabel{34.5}{21.9}{\mathrm{e}_1}
        \reconlabel{35.8}{26.3}{\mathrm{e}_2}
        \reconlabel{35.6}{17.2}{\query}
        \reconlabel{27.4}{21.4}{\anchor}
        \reconlabel{86.5}{17.2}{\query}
    \end{overpic}
    \par\smallskip
    \setlength{\tabcolsep}{0pt}
    \small
    \begin{tabular}{@{}>{\centering\arraybackslash}p{.4909\linewidth}@{\hspace{.0182\linewidth}}>{\centering\arraybackslash}p{.4909\linewidth}@{}}
        \textbf{(a)} Nearest sites of $\anchor$ &
        \textbf{(b)} Soft surface
    \end{tabular}
    \par\smallskip
    \definecolor{legendsite}{HTML}{E33C3F}
    \definecolor{legendsoft}{HTML}{7B4BC4}
    \definecolor{legendhard}{HTML}{1B1F23}
    \definecolor{legendgt}{HTML}{2F6FB5}
    \footnotesize
    \mbox{\textcolor{legendsite}{$\bullet$}\,interior site}\enspace
    \mbox{\textcolor{legendsite}{$\blacktriangle$}\,exterior site}\enspace
    \mbox{\textcolor{legendgt}{\rule[0.5ex]{1.2em}{1pt}}\,ground truth}\\
    \mbox{\textcolor{legendsoft}{\rule[0.5ex]{1.2em}{0.5pt}}\,isoline of $f$}\enspace
    \mbox{\textcolor{legendsoft}{\rule[0.5ex]{0.4em}{1pt}\kern.15em\rule[0.5ex]{0.4em}{1pt}\kern.15em\rule[0.5ex]{0.4em}{1pt}}\,soft surface}\enspace
    \mbox{\textcolor{legendhard}{\rule[0.5ex]{1.2em}{1pt}}\,hard surface}%
    \endgroup
    \caption{%
    \textbf{Reconstruction loss} --
    (a) A query point~$\query$ is mapped to its anchor~$\anchor$ on the ground-truth surface, and we keep the $\Kin{=}\Kout{=}2$ interior and exterior sites with the smallest power distance to~$\anchor$.
    (b) Every selected interior/exterior pair defines a candidate face, and a smooth maximum over the faces of each interior site followed by a smooth minimum over the interior sites gives the soft signed distance~$f$.
    Its zero level set, the soft surface, approaches the hard surface as $\beta\to\infty$, while its isolines stay smooth at the concave neck; for display, $f$ is evaluated everywhere with the nearest sites of each point.
    }
    \label{fig:\currfilebase}
\end{figure}

%% file: fig/method_decomposition_loss/method_decomposition_loss.tex
\begin{figure}[t]
    \centering
    \begingroup
    \definecolor{legendinternal}{HTML}{087F8C}
    \definecolor{legendexternal}{HTML}{AE2A68}
    \definecolor{legendsite}{HTML}{E33C3F}
    \definecolor{legendouter}{HTML}{7C898E}
    \begin{overpic}[width=\linewidth,percent,trim=0 13bp 0 0,clip]{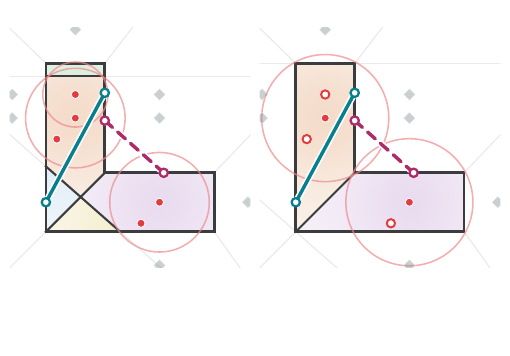}
        \put(25.5,61.1){\makebox(0,0){\footnotesize\bfseries Before merging: 5 cells}}
        \put(74.5,61.1){\makebox(0,0){\footnotesize\bfseries After merging: 2 cells}}
        \put(5,3.7){\makebox(0,0)[l]{\scriptsize\textcolor{legendinternal}{\rule[.4ex]{1.1em}{1.2pt}}\,internal}}
        \put(25,3.7){\makebox(0,0)[l]{\scriptsize\textcolor{legendexternal}{\rule[.4ex]{.32em}{1.2pt}\kern.13em\rule[.4ex]{.32em}{1.2pt}\kern.13em\rule[.4ex]{.32em}{1.2pt}}\,external}}
        \put(49,3.7){\makebox(0,0)[l]{\scriptsize\textcolor{legendsite}{$\bullet$}\,interior}}
        \put(66,3.7){\makebox(0,0)[l]{\scriptsize\textcolor{legendouter!40}{$\blacklozenge$}\,exterior}}
        \put(83,3.7){\makebox(0,0)[l]{\scriptsize\textcolor{legendsite}{$\circ$}\,inactive}}
    \end{overpic}
    \endgroup
    \caption{%
    \textbf{Partition loss} --
    Using the soft same-site probability in \cref{eq:soft_prob_decomp}, the loss maximizes the probability that an internal pair is represented by the same site and minimizes it for an external pair.
    The merging property of power diagrams allows smaller cells to shrink until they become empty, reducing the number of convex parts.
    Accordingly, without the partition loss (left) the prediction is over-segmented into many small parts, whereas with it (right) redundant sites are ``absorbed'' by their neighbors, yielding fewer parts and a more ideal decomposition.
    }
    \label{fig:\currfilebase}
\end{figure}

%% file: fig/method_car_acd/method_car_acd.tex
\begin{figure}[t]
    \centering
    \begingroup
    \definecolor{legendgt}{HTML}{288563}
    \definecolor{legendcar}{HTML}{3B3C3E}
    \definecolor{legendacd}{HTML}{AE2A68}
    \definecolor{legendsite}{HTML}{E33C3F}
    \definecolor{legendouter}{HTML}{7C898E}
    \begin{overpic}[width=\linewidth,percent]{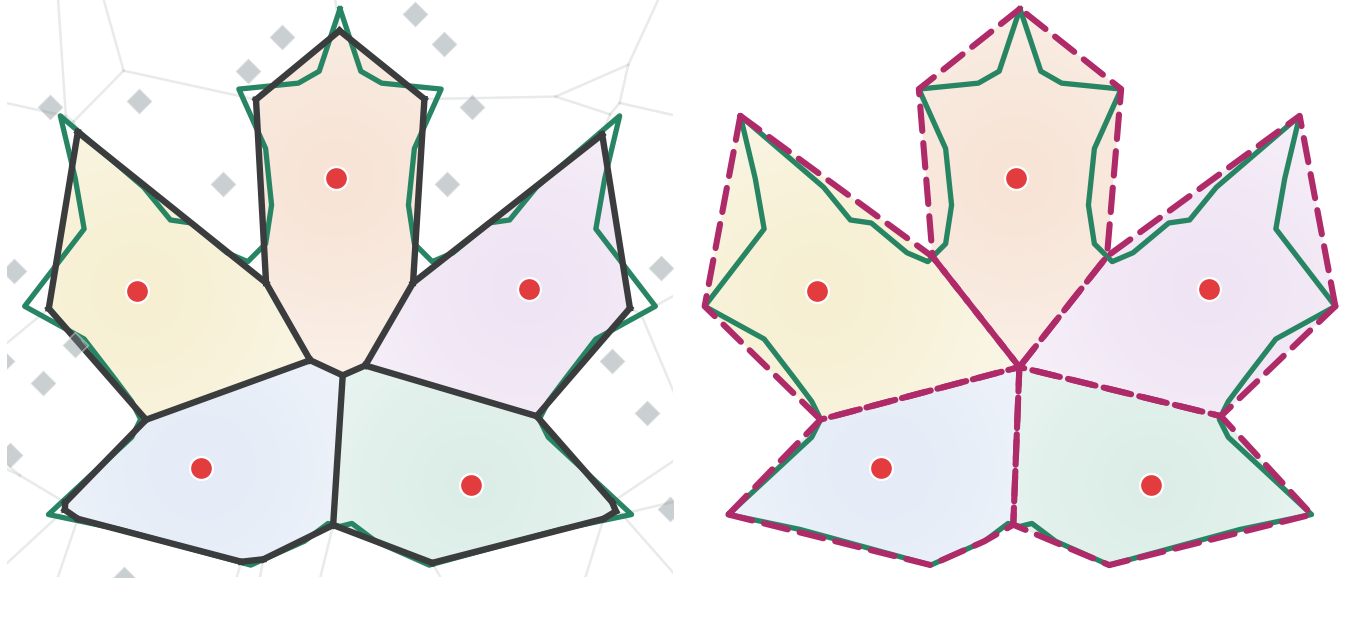}
        \put(6,2.4){\makebox(0,0)[l]{\scriptsize\textcolor{legendgt}{\rule[.4ex]{1em}{1.1pt}}\,GT}}
        \put(23,2.4){\makebox(0,0)[l]{\scriptsize\textcolor{legendcar}{\rule[.4ex]{1em}{1.1pt}}\,CAR}}
        \put(40,2.4){\makebox(0,0)[l]{\scriptsize\textcolor{legendacd}{\rule[.4ex]{.3em}{1.1pt}\kern.12em\rule[.4ex]{.3em}{1.1pt}\kern.12em\rule[.4ex]{.3em}{1.1pt}}\,ACD}}
        \put(59,2.4){\makebox(0,0)[l]{\scriptsize\textcolor{legendsite}{$\bullet$}\,interior}}
        \put(79,2.4){\makebox(0,0)[l]{\scriptsize\textcolor{legendouter!40}{$\blacklozenge$}\,exterior}}
    \end{overpic}
    \endgroup
    \caption{%
    \textbf{CAR / ACD inference} --
    \at{%
    (left) At inference, we build the power diagram from the predicted sites, discard interior sites whose cells are empty, and take the power cell of each remaining interior site as one convex part, yielding the CAR.
    (right) To compute the ACD, we assign each vertex of the input shape to the interior cell whose face is closest to it, and compute the convex hull of the vertices assigned to each cell.
    }
    }
    \label{fig:\currfilebase}
\end{figure}

%% file: fig/qual_fixed_budget/qual_fixed_budget.tex
\begin{minipage}[t]{\linewidth}
    \centering
    \raisebox{8mm}{%
  \begin{overpic}[width=\linewidth,percent]{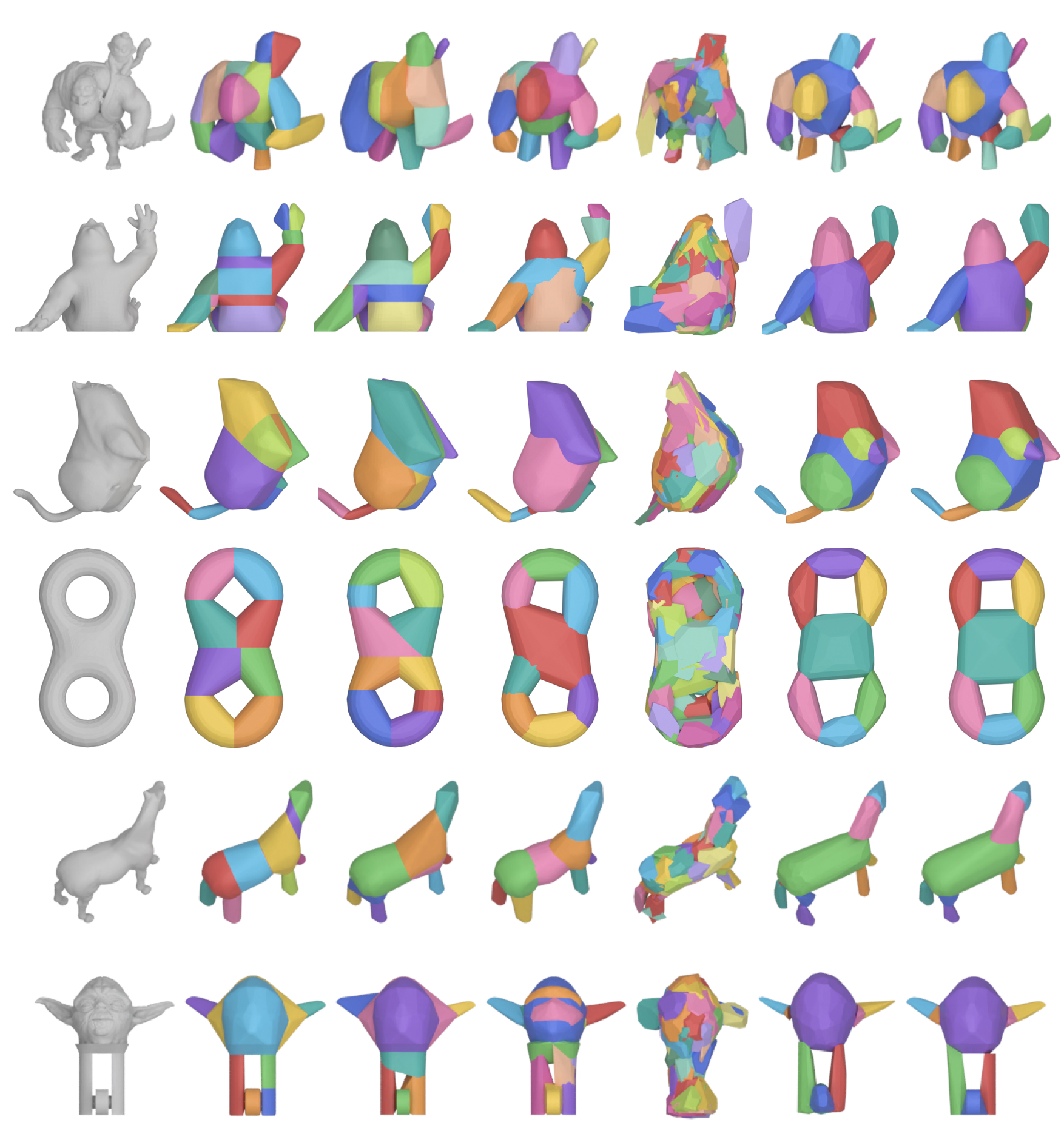}
    \setlength{\unitlength}{0.01\linewidth}
    \put(9.81,-2.2){\makebox(0,0){\fontsize{5}{6}\selectfont\rmfamily GT Mesh}}
    \put(23.97,-2.2){\makebox(0,0){\fontsize{5}{6}\selectfont\rmfamily CoACD}}
    \put(38.11,-2.2){\makebox(0,0){\fontsize{5}{6}\selectfont\rmfamily CuACD}}
    \put(52.25,-2.2){\makebox(0,0){\fontsize{5}{6}\selectfont\rmfamily LCD}}
    \put(65.05,-2.2){\makebox(0,0){\fontsize{5}{6}\selectfont\rmfamily CvxNet}}
    \put(77.68,-2.2){\makebox(0,0){\fontsize{5}{6}\selectfont\rmfamily \shortstack{Power-\\CAR}}}
    \put(91.70,-2.2){\makebox(0,0){\fontsize{5}{6}\selectfont\rmfamily \shortstack{Power-\\ACD}}}
  \end{overpic}%
  }
    \captionof{figure}{%
    \textbf{Qualitative comparison} --
    \at{%
    We compare PowerCAR and PowerACD with ACD and CAR baselines at fixed granularity.
    Both our CAR and ACD outputs outperform the baselines in terms of decomposition and reconstruction quality.
    }
    }
    \label{fig:\currfilebase}
\end{minipage}

%% file: tab/fixed-granularity.tex
\begin{table*}[t]
    \centering
    \small
    \renewcommand{\rankplain}[1]{\rankslot{}#1}
    \renewcommand{\rankone}[1]{\rankslot{\rankmedal{rankgold}}#1}
    \renewcommand{\ranktwo}[1]{\rankslot{\rankmedal{ranksilver}}#1}
    \renewcommand{\rankthree}[1]{\rankslot{\rankmedal{rankbronze}}#1}
    \setlength{\tabcolsep}{8pt}
    \renewcommand{\arraystretch}{1.15}
    \resizebox{\linewidth}{!}{%
    \begin{tabular}{@{}l*{3}{rrr}@{}}
        & \multicolumn{3}{c}{\textbf{V-HACD}}
        & \multicolumn{3}{c}{\textbf{PartObjaverse-Tiny}}
        & \multicolumn{3}{c}{\textbf{Thingi10k}} \\
        \cmidrule(lr){2-4}\cmidrule(lr){5-7}\cmidrule(l){8-10}
        \textbf{Method} & Con.~$\downarrow$ & Recon.~$L_1$~$\downarrow$ & Cov.~$\uparrow$ & Con.~$\downarrow$ & Recon.~$L_1$~$\downarrow$ & Cov.~$\uparrow$ & Con.~$\downarrow$ & Recon.~$L_1$~$\downarrow$ & Cov.~$\uparrow$ \\
        \midrule
        V-HACD~\citep{mamou2016vhacd} & \rankplain{0.1634} & \rankplain{0.0330} & \rankplain{62.91} & \rankplain{0.1789} & \rankplain{0.0372} & \rankplain{52.79} & \rankplain{0.1862} & \rankplain{0.0332} & \rankplain{66.50} \\
        CuACD~\citep{shi2026cuacd} & \rankplain{0.1726} & \rankplain{0.0289} & \rankplain{70.07} & \rankplain{0.1823} & \rankplain{0.0358} & \rankplain{57.64} & \rankplain{0.1533} & \rankplain{0.0279} & \rankplain{71.05} \\
        VisACD~\citep{fokin2026visacd} & \rankplain{0.1577} & \rankplain{0.0385} & \rankplain{58.04} & \rankplain{0.1748} & \rankplain{0.0410} & \rankplain{43.90} & \rankplain{0.1630} & \rankplain{0.0396} & \rankplain{61.57} \\
        BSP-Net~\citep{chen2020bsp} & \rankplain{0.1573} & \rankplain{0.0391} & \rankplain{58.59} & \rankplain{0.2075} & \rankplain{0.0389} & \rankplain{54.57} & \rankplain{0.1990} & \rankplain{0.0426} & \rankplain{51.55} \\
        CvxNet-S~\citep{deng2020cvxnet} & \rankplain{0.1507} & \rankplain{0.0378} & \rankplain{63.60} & \rankplain{0.1673} & \rankplain{0.0383} & \rankplain{60.19} & \rankplain{0.1952} & \rankplain{0.0446} & \rankplain{53.63} \\
        CvxNet-L~\citep{deng2020cvxnet} & \rankplain{0.1428} & \rankplain{0.0330} & \rankplain{63.60} & \rankthree{0.1574} & \rankplain{0.0329} & \rankplain{60.19} & \rankplain{0.1889} & \rankplain{0.0419} & \rankplain{53.63} \\
        CoACD~\citep{wei2022approximate} & \rankthree{0.1382} & \rankplain{0.0330} & \rankplain{68.04} & \rankplain{0.1630} & \rankplain{0.0384} & \rankplain{54.18} & \rankthree{0.1501} & \rankplain{0.0304} & \rankthree{74.13} \\
        LCD~\citep{learningconvexdecomp2026} & \rankplain{0.1503} & \rankthree{0.0252} & \rankthree{73.56} & \rankplain{0.1658} & \rankthree{0.0316} & \rankthree{62.19} & \rankplain{0.1751} & \rankone{0.0268} & \rankplain{70.51} \\
        \textbf{PowerACD (ours)} & \ranktwo{0.1278} & \ranktwo{0.0226} & \rankone{78.42} & \ranktwo{0.1426} & \ranktwo{0.0297} & \ranktwo{67.86} & \ranktwo{0.1497} & \ranktwo{0.0270} & \ranktwo{76.02} \\
        \textbf{PowerCAR (ours)} & \rankone{0.0964} & \rankone{0.0223} & \ranktwo{78.02} & \rankone{0.1089} & \rankone{0.0293} & \rankone{74.18} & \rankone{0.1166} & \rankthree{0.0271} & \rankone{76.19} \\
    \end{tabular}
    }%
    \captionof{table}{%
    \textbf{Quantitative comparison} --
    \at{%
    We compare PowerCAR and PowerACD with ACD and CAR baselines at fixed granularity.
    We report concavity~(Con.), the reconstruction $L_1$ error, and surface coverage~(Cov.) at threshold $\tau{=}0.01$.
    }
    }
    \label{tab:fixed-granularity}
\end{table*}

%% file: sec/4_exp.tex
\section{Experiments}
\label{experiments}

\subsection{Implementation details}
\label{subsec:implementation}

\paragraph{Training data}
We train on Hy3D-Bench~\cite{hunyuan3d2026hy3dbenchgeneration3dassets}, a collection of $350K$ watertight meshes derived from Objaverse~\cite{deitke2023objaversexl,deitke2022objaverse}, whose geometry improves training stability and whose scale is comparable to the Objaverse split used by \citet{learningconvexdecomp2026}.
All shapes are normalized to $[-0.5, 0.5]^3$.
For each shape, we sample $500K$ volumetric query points with ground-truth SDF supervision, and $10K$ surface points as input to the LitePT~\cite{yue2026litept} encoder.

\paragraph{Architecture}
The decoder has a hidden dimension of $512$ and consists of $2$ cross-attention layers, which gather encoder features at the randomly sampled sites, followed by $8$ self-attention layers.

\paragraph{Hyper-parameters}
We train with $\Kin$ interior seed sites drawn uniformly from $[10, 20]$ per mesh and $\Kout {=} 1{,}024$ exterior seed sites, for $250{,}000$ steps on a single H200 GPU with a batch size of $80$.
The seeds are resampled at every training iteration, which reduces the sensitivity to the sampling during inference (\cref{sec:inference}) and teaches the network to move the sites where they are needed and to adjust their weights to cover regions that received no seed.
During training, in~\cref{eq: loss} we set $\lambda_{1}{=}1.0$ and $\lambda_{2}{=}0.0005$.

\subsection{Baseline comparisons}

\paragraph{Evaluation datasets}
We evaluate on three datasets: V-HACD~\cite{mamou2016vhacd}, PartObjaverse-Tiny~\cite{yang2024sampart3d}, and Thingi10K~\cite{Thingi10K}, where V-HACD and Thingi10K are common benchmarks for convex decomposition.
V-HACD contains about 61 models of mechanical objects, animals, and human body parts, PartObjaverse-Tiny is a curated subset of Objaverse with 200 objects, and from Thingi10K, which contains 10,000 3D-printing models, we randomly sample around $170$ shapes.

\paragraph{Evaluation metrics}
Following previous work~\cite{learningconvexdecomp2026,deng2020cvxnet}, we evaluate reconstruction quality, concavity, compactness, surface coverage, and part intersection.
Reconstruction error is the $L_{1}$ symmetric Chamfer distance between the input mesh $\mathcal{M}$ and the Boolean union of the predicted convex parts $\mathcal{C}_{i}$.
Concavity of a part $\mathcal{C}_{i}$ is the maximum of the surface and volume Hausdorff distances between its covered region $P_{i}{=}\mathcal{M} \cap \mathcal{C}_{i}$ and $\mathrm{hull}(P_i)$, and we report the maximum over parts.
Compactness is the mean number of retained parts.
Surface coverage is the percentage of points sampled on the input surface that lie within distance $\tau$ of the union of the predicted convex parts, where we use $\tau{=}0.01$.
The intersection ratio measures part overlap as the Boolean intersection volume summed over all unordered part pairs, normalized by the total part volume: $\mathrm{Intersection\ Ratio} = \sum_{i<j} |\mathcal{C}_{i} \cap \mathcal{C}_{j}| \,/\, \sum_i |\mathcal{C}_{i}|$.

\paragraph{Baselines}
We compare against methods that take a shape as input and return a union of convexes, which fall into two categories:
\begin{enumerate*}[label=(\arabic*)]
\item approximate convex decomposition (ACD) methods, which estimate convex hulls of parts of an input mesh, namely V-HACD~\cite{mamou2016vhacd}, CoACD~\cite{wei2022approximate}, CuACD~\cite{shi2026cuacd}, VisACD~\cite{fokin2026visacd}, and Learning Convex Decomposition via Feature Fields (LCD)~\cite{learningconvexdecomp2026}; and
\item convex approximate reconstruction (CAR) methods, which directly predict convex parts, namely CvxNet~\cite{deng2020cvxnet} and BSP-Net~\cite{chen2020bsp}.
\end{enumerate*}
For a fair comparison, we train two CvxNet variants: CvxNet-L with $50$ parts, following LCD~\cite{learningconvexdecomp2026}, and CvxNet-S with $12$ parts to match our model's average output part count.
\at{We report them as CvxNet-L and CvxNet-S in \Cref{tab:fixed-granularity}.}
We compare the decomposition quality of our predicted parts directly with both ACD and CAR baselines at a fixed part budget.
Following the evaluation protocol of LCD~\cite{learningconvexdecomp2026}, we set the hyperparameters of the ACD baselines to match the decomposition granularity of our method for quantitative comparisons.
CvxNet and BSP-Net cannot vary the number of parts, so we evaluate against the fixed part budgets they produce.
\agent{In a second setting, we fix the concavity instead: we set the concavity thresholds of the ACD baselines to match the concavity of our method, and compare reconstruction error, part count, and polygon count~(\cref{tab:fixed-concavity}).}
\input{tab/intersection-ratio}
\begin{table*}[t]
    \centering
    \input{tab/fixed-concavity}
\end{table*}

\paragraph{Results and discussion}
\at{\Cref{fig:qual_fixed_budget} shows qualitative comparisons, while \Cref{tab:fixed-granularity} reports quantitative results at fixed granularity.}
Both our CAR model~(PowerCAR) and our ACD model~(PowerACD) outperform their corresponding learning-based and classical baselines.
ACD methods in general place cuts in regions that do not require them, which increases the part count and reduces compactness.
\Cref{fig:num-components-concavity-recon} shows that PowerACD consistently outperforms LCD~\cite{learningconvexdecomp2026}, achieving lower concavity across all evaluated granularity levels.

For reconstruction methods, concavity should not be interpreted in isolation but together with the reconstruction $L_1$ error.
Unlike ACD methods, which partition the entire input mesh, reconstruction methods can drop parts of the shape, which simplifies the regions they cover and can artificially lower their concavity, but increases the reconstruction error.
A low concavity is therefore only meaningful if it comes with both a low reconstruction $L_1$ error and a high surface coverage.
PowerCAR achieves both, which shows its superiority in decomposition quality while also surpassing the baselines in accuracy and reconstruction quality.
\at{PowerCAR and PowerACD attain the highest surface coverage, the lowest reconstruction error, and a low concavity among all baseline methods on every dataset~(\cref{tab:fixed-granularity}), i.e., their convex parts cover the input surface more completely than the baselines.}

\agent{%
At matched concavity, PowerCAR and PowerACD achieve the lowest reconstruction error while using the fewest convex components on all three datasets~(\cref{tab:fixed-concavity}).
The ACD baselines, including LCD, need more components to reach the same concavity, whereas our method adaptively selects the number of parts and places cuts only where they are needed.
PowerCAR also has the lowest polygon count, several times lower than that of the ACD methods, making it compact in terms of both parts and polygons.
}
\input{tab/runtime-comparison}
Because power cells cannot overlap by construction, PowerCAR attains a nearly zero intersection ratio, the lowest among all methods~(\cref{tab:intersection-ratio}).
PowerACD has a non-zero intersection ratio since the convex hulls of its parts can overlap, but it is still an order of magnitude lower than that of the other learning-based baselines, which produce significantly overlapping components.
Our method is also faster than all baselines~(\cref{tab:runtime-comparison}) because it obtains convex parts by constructing a power diagram from sites predicted in a single forward pass.
The ACD mapping is also simple: it assigns each ground-truth mesh vertex to a part by computing its distances to the CAR faces.
\agent{We also report a physical simulation application in the \SupplementaryMaterial.}
\input{fig/quant_singlecol_placeholder/quant_singlecol_placeholder}
\input{fig/ablation_loss/ablation_loss}

\subsection{Analysis and ablations}
\paragraph{Varying decomposition loss weight~($\lambda_2$)}
We vary the $\lambda_2$ parameter and compare concavity and part count at decreasing values of $\lambda_2$.
As shown in \Cref{fig:ablation_loss}, varying $\lambda_2$ yields decreasing levels of shape abstraction, trading off lower concavity against the number of pieces.

\paragraph{Power diagram vs Voronoi diagram}
\at{We ablate the effect of the weighted sites of the power diagram by comparing against its unweighted special case, a Voronoi diagram, in which all site weights are equal~(\cref{fig:ablation_loss}).}
Disabling site weights increases both concavity and reconstruction error, while removing the partition loss leaves the prediction over-segmented with $1.5\times$ more parts.

%% file: tab/intersection-ratio.tex
\begin{table}[t]
    \centering
    \small
    \newcommand{\irentry}[2]{\makebox[0pt][r]{#1\hspace{0.3em}}\makebox[2em][r]{#2}}
    \renewcommand{\rankplain}[1]{\irentry{}{#1}}
    \renewcommand{\rankone}[1]{\irentry{\rankmedal{rankgold}}{#1}}
    \renewcommand{\ranktwo}[1]{\irentry{\rankmedal{ranksilver}}{#1}}
    \renewcommand{\rankthree}[1]{\irentry{\rankmedal{rankbronze}}{#1}}
    \setlength{\tabcolsep}{4pt}
    \renewcommand{\arraystretch}{1.15}
    \resizebox{\linewidth}{!}{%
    \begin{tabular}{@{}lccc@{}}
        \textbf{Method} & \textbf{V-HACD} & \textbf{PartObjaverse-Tiny} & \textbf{Thingi10k} \\
        \midrule
        CvxNet-L~\citep{deng2020cvxnet} & \rankplain{0.48} & \rankplain{0.48} & \rankplain{0.49} \\
        CvxNet-S~\citep{deng2020cvxnet} & \rankplain{0.36} & \rankplain{0.36} & \rankplain{0.40} \\
        BSP-Net~\citep{chen2020bsp} & \rankplain{1.04} & \rankplain{1.02} & \rankplain{1.11} \\
        LCD~\citep{learningconvexdecomp2026} & \rankthree{0.11} & \rankthree{0.15} & \rankthree{0.15} \\
        \textbf{PowerACD (ours)} & \ranktwo{{0.01}} & \ranktwo{{0.02}} & \ranktwo{{0.01}} \\
        \textbf{PowerCAR (ours)} & \rankone{\at{0.00}} & \rankone{\at{0.00}} & \rankone{\at{0.00}} \\
    \end{tabular}
    }
    \captionof{table}{%
    {\textbf{Intersection ratio} --}
    \at{%
    We compare PowerCAR and PowerACD with learning-based methods using intersection ratio~(IR), where lower values indicate less overlap.
    PowerCAR's intersection ratios are numerically zero, as its power cells cannot overlap by construction.
    PowerACD has nonzero intersection ratios because its convex hulls can overlap, but they remain an order of magnitude lower than those of the competing methods.
    }
    }
    \label{tab:intersection-ratio}
\end{table}

%% file: tab/fixed-concavity.tex
\begin{minipage}[t]{\linewidth}
    \centering
    \small
    \setlength{\tabcolsep}{3pt}
    \renewcommand{\arraystretch}{1.15}
    \resizebox{\linewidth}{!}{%
    \begin{tabular}{@{}l*{3}{rrr}@{}}
        & \multicolumn{3}{c}{\textbf{V-HACD}}
        & \multicolumn{3}{c}{\textbf{PartObjaverse-Tiny}}
        & \multicolumn{3}{c}{\textbf{Thingi10k}} \\
        \cmidrule(lr){2-4}\cmidrule(lr){5-7}\cmidrule(l){8-10}
        \textbf{Method} & Recon.~$L_1$~$\downarrow$ & \#Comp~$\downarrow$ & \#Poly~$\downarrow$ & Recon.~$L_1$~$\downarrow$ & \#Comp~$\downarrow$ & \#Poly~$\downarrow$ & Recon.~$L_1$~$\downarrow$ & \#Comp~$\downarrow$ & \#Poly~$\downarrow$ \\
        \midrule
        V-HACD~\citep{mamou2016vhacd} & \rankplain{0.0292} & \rankplain{13.67} & \rankplain{13,055} & \rankplain{0.0300} & \rankplain{35.59} & \rankplain{10,413} & \rankplain{0.0292} & \rankplain{14.38} & \rankplain{8,931} \\
        CoACD~\citep{wei2022approximate} & \rankplain{0.0315} & \rankthree{10.54} & \rankplain{14,811} & \rankplain{0.0329} & \rankplain{23.41} & \rankplain{10,122} & \rankplain{0.0304} & \ranktwo{9.61} & \rankplain{7,839} \\
        CuACD~\citep{shi2026cuacd} & \rankplain{0.0229} & \rankplain{18.69} & \rankplain{14,349} & \rankthree{0.0298} & \rankplain{21.88} & \rankplain{9,490} & \rankplain{0.0257} & \rankplain{11.98} & \rankplain{6,319} \\
        VisACD~\citep{fokin2026visacd} & \rankplain{0.0351} & \ranktwo{10.38} & \rankplain{12,362} & \rankplain{0.0375} & \rankthree{19.94} & \rankplain{11,784} & \rankplain{0.0359} & \rankthree{10.61} & \rankplain{10,386} \\
        LCD~\citep{learningconvexdecomp2026} & \rankthree{0.0229} & \rankplain{12.80} & \rankplain{15,423} & \rankplain{0.0303} & \ranktwo{17.00} & \rankplain{11,198} & \rankthree{0.0235} & \rankplain{12.31} & \rankplain{9,218} \\
        BSP-Net~\citep{chen2020bsp} & \rankplain{0.0391} & \rankplain{23.28} & \ranktwo{2,397} & \rankplain{0.0389} & \rankplain{22.03} & \ranktwo{2,272} & \rankplain{0.0426} & \rankplain{23.83} & \ranktwo{2,193} \\
        CvxNet~\citep{deng2020cvxnet} & \rankplain{0.0330} & \rankplain{49.78} & \rankthree{2,990} & \rankplain{0.0329} & \rankplain{49.77} & \rankthree{2,904} & \rankplain{0.0419} & \rankplain{49.55} & \rankthree{2,858} \\
        \textbf{PowerCAR (ours)} & \rankone{0.0223} & \rankone{9.87} & \rankone{1,943} & \rankone{0.0293} & \rankone{13.81} & \rankone{2,140} & \rankone{0.0231} & \rankone{9.37} & \rankone{1,879} \\
        \textbf{PowerACD (ours)} & \ranktwo{0.0226} & \rankone{9.87} & \rankplain{14,916} & \ranktwo{0.0297} & \rankone{13.81} & \rankplain{10,101} & \ranktwo{0.0233} & \rankone{9.37} & \rankplain{6,222} \\
    \end{tabular}
    }%
    \captionof{table}{%
    \textbf{Fixed concavity comparison.}
    \agent{We compare PowerCAR and PowerACD with ACD and reconstruction baselines at a matched concavity level on three datasets.}
    We report reconstruction $L_1$ error~(Recon.~$L_1$), the number of convex components~(\#Comp), and polygon count~(\#Poly); lower is better for all metrics.
    \agent{%
    PowerCAR and PowerACD achieve the lowest reconstruction error with the fewest components.
    PowerCAR does so with the lowest polygon count, making it the most compact representation.
    }%
    }

    \label{tab:\currfilebase}
\end{minipage}

%% file: tab/runtime-comparison.tex
\begin{table}[t]
    \centering
    \small
    \setlength{\tabcolsep}{7pt}
    \renewcommand{\arraystretch}{1.0}
    \resizebox{\linewidth}{!}{%
    \begin{tabular}{@{}lrrr@{}}
        \textbf{Method} & \textbf{V-HACD} & \textbf{PartObjaverse-Tiny} & \textbf{Thingi10k} \\
        \midrule
        V-HACD~\citep{mamou2016vhacd} & \rankplain{4.610} & \rankplain{5.010} & \rankplain{3.130} \\
        CoACD~\citep{wei2022approximate} & \rankplain{12.400} & \rankplain{12.310} & \rankplain{10.150} \\
        CuACD~\citep{shi2026cuacd} & \rankplain{4.370} & \rankplain{3.340} & \rankplain{0.833} \\
        VisACD~\citep{fokin2026visacd} & \rankplain{5.810} & \rankplain{8.160} & \rankplain{5.847} \\
        BSP-Net~\citep{chen2020bsp} & \rankthree{0.405} & \rankthree{0.395} & \rankplain{0.368} \\
        CvxNet~\citep{deng2020cvxnet} & \ranktwo{0.125} & \ranktwo{0.120} & \ranktwo{0.118} \\
        LCD~\citep{learningconvexdecomp2026} & \rankplain{2.373} & \rankplain{10.800} & \rankplain{7.390} \\
        \textbf{PowerACD (ours)} & \rankplain{\at{1.527}} & \rankplain{\at{2.809}} & \rankthree{\at{0.260}} \\
        \textbf{PowerCAR (ours)} & 0.072\rankslot{\rankmedal{rankgold}} & 0.066\rankslot{\rankmedal{rankgold}} & 0.070\rankslot{\rankmedal{rankgold}} \\
    \end{tabular}
    }
    \captionof{table}{%
    \textbf{Runtime comparison} --
    Runtime~(in secs) of the classical / learning-based ACD, and reconstruction baselines compared with PowerCAR on three datasets.
    PowerCAR is faster than all baselines on every dataset, since it predicts the convex parts in a single forward pass instead of searching for cuts for every shape.
    }
    \label{tab:runtime-comparison}
\end{table}

%% file: fig/quant_singlecol_placeholder/quant_singlecol_placeholder.tex
\begin{figure}[tb]
    \centering
    \includegraphics[width=\linewidth]{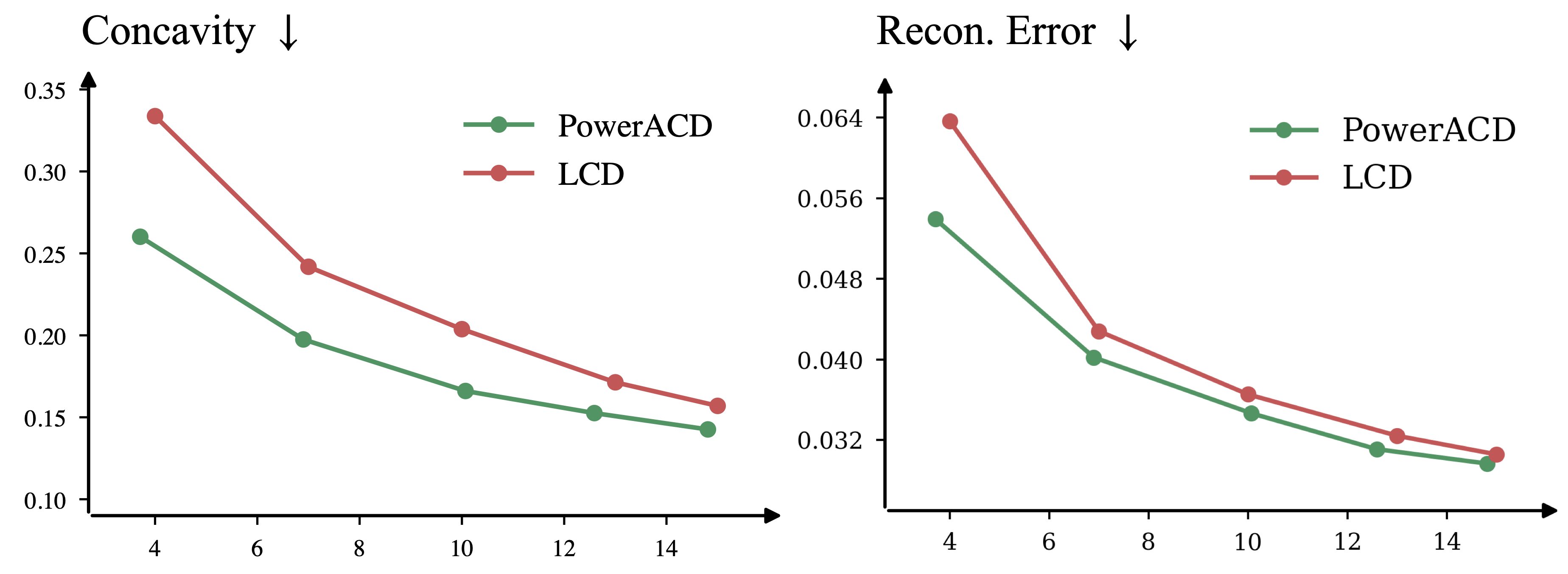}
    \caption{%
    \textbf{Varying the component budget} --
    Concavity~(left) and reconstruction error~(right) as a function of the amount of granularity for PowerACD and LCD~\cite{learningconvexdecomp2026}.
    PowerACD achieves lower concavity than LCD across all component budgets, along with a lower reconstruction error.
    }
    \label{fig:num-components-concavity-recon}
\end{figure}

%% file: fig/ablation_loss/ablation_loss.tex
\begin{figure}[!t]
    \centering
    \raisebox{5mm}{%
    \begin{overpic}[width=\columnwidth,percent]{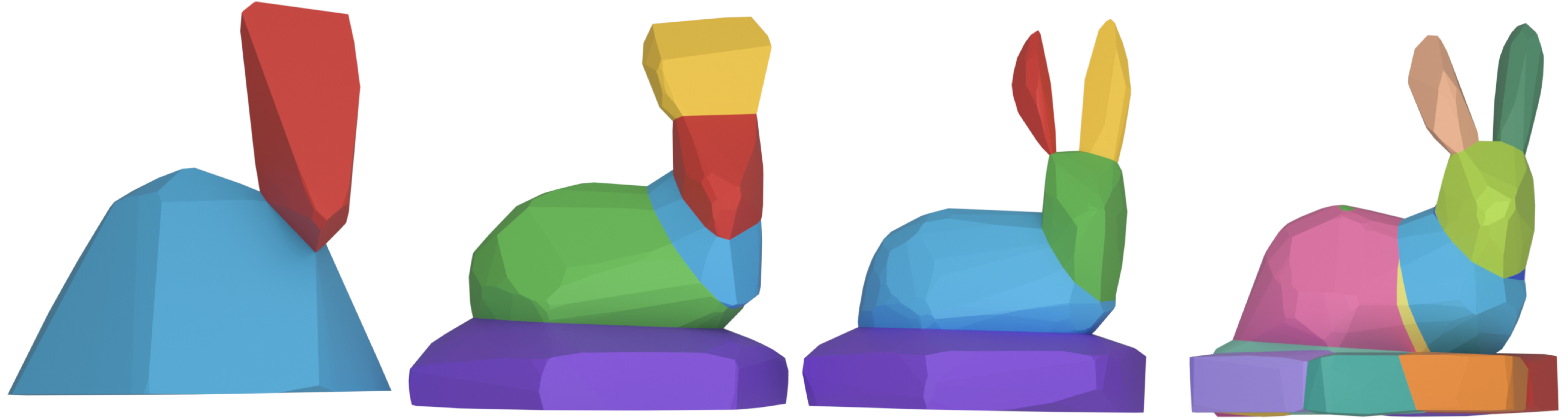}
        \put(12.5,-3){\makebox(0,0){\scriptsize $\lambda_2=0.005$}}
        \put(37.5,-3){\makebox(0,0){\scriptsize $\lambda_2=0.001$}}
        \put(62.5,-3){\makebox(0,0){\scriptsize $\lambda_2=0.0005$}}
        \put(87.5,-3){\makebox(0,0){\scriptsize $\lambda_2=0.0001$}}
    \end{overpic}%
    }
    \smallskip
    \small
    \setlength{\tabcolsep}{8pt}
    \renewcommand{\arraystretch}{1.15}
    \resizebox{\linewidth}{!}{%
    \begin{tabular}{@{}cccccc@{}}
        $\mathcal{L}_{\mathrm{rec}}$
          & $\mathcal{L}_{\mathrm{partition}}$
          & \textbf{Site weights}
          & \textbf{Con. $\downarrow$}
          & \textbf{CD $\downarrow$}
          & \textbf{\#P $\downarrow$} \\
        \midrule
        $\checkmark$ & & $\checkmark$ & \textbf{0.1223} & \textbf{0.0237} & 14.4 \\
        $\checkmark$ & $\checkmark$ & & 0.1386 & 0.0401 & 15.2 \\
        \rowcolor{blue!7}
        $\checkmark$ & $\checkmark$ & $\checkmark$
          & 0.1241 & 0.0259 & \textbf{10.8} \\
    \end{tabular}
    }
    \vspace{-1em}
    \caption{%
    \textbf{Ablation study} --
Decreasing the loss weight yields finer decompositions.
The partition loss $\mathcal{L}_{\mathrm{partition}}$ reduces the average part count.
Without site weights, the Voronoi variant has higher concavity, reconstruction error, and part count than both weighted variants.
    }
    \label{fig:\currfilebase}
\end{figure}

%% file: sec/6_conclusion.tex
\section{Conclusions}

We introduced PowerCAR, a feed-forward learned approach to convex approximate reconstruction that approximates a 3D shape by non-overlapping convex pieces, given by the interior cells of a power diagram.
\at{Convexity and non-overlap hold by construction, so training focuses entirely on \textit{accuracy} and \textit{compactness}.
We train without ground-truth decompositions, using a reconstruction loss to fit the shape and a partition loss to merge pieces.
Remarkably, the number of pieces is not fixed in advance but emerges for each shape as a by-product of feed-forward prediction.}

Without retraining, the same prediction also yields an approximate convex decomposition.
On V-HACD, PartObjaverse-Tiny, and Thingi10K, both PowerCAR and PowerACD achieve lower concavity at matched granularity and run faster than optimization-based and learned ACD baselines.
The low polygon count and non-overlapping parts of PowerCAR enable a $4.5\times$ simulation speedup over LCD; see the~\SupplementaryMaterial.

%% file: sec/X_suppl.tex
\clearpage
\setcounter{page}{1}
\maketitlesupplementary
\appendix

\input{fig/simulation_env/simulation_env}

\section{Other Implementation Details}
\subsection{Encoder Architecture}
We use LitePT-S as a hierarchical point-cloud encoder.
Input XYZ coordinates are voxelized at a resolution of $0.02$, with coordinates averaged within each occupied voxel.
The encoder consists of five stages with channel dimensions $(36, 72, 144, 252, 504)$ and $(2, 2, 2, 6, 2)$ blocks, respectively, connected by stride-$2$ grid pooling.
The first three stages use residual sparse 3D convolutions, while the final two use serialized self-attention with rotary positional encoding and feed-forward layers.
The resulting $504$-dimensional features are converted into a fixed set of $256$ decoder memory tokens by random subsampling when more tokens are available, or padding with the per-shape mean feature otherwise.
\subsection{Decoder Architecture}
We use a Transformer decoder with a hidden dimension of $512$ and eight attention heads.
Each initial site is encoded using a sinusoidal positional encoding with $10$ frequency bands, linearly projected to $512$ dimensions, and augmented with a learned embedding indicating whether the site is interior or exterior.
Encoder features are likewise projected from $504$ to $512$ dimensions.
Two cross-attention blocks condition the site queries on the encoder features, followed by eight self-attention blocks that capture interactions among sites.
Each block uses pre-layer normalization, residual connections, and a two-layer feed-forward network with a hidden dimension of $2048$ and GELU activation.
Following a final layer normalization, two linear prediction heads output a 3D displacement and a scalar power weight for each site.
The displacement is added to the initial site position, while the power weight is constrained to be positive through a Softplus activation.
\subsection{Preprocessing and Surface Extraction}
For both training and inference, we process each shape into a manifold, watertight mesh following the protocol in 
\cite{Biao_2022_3DILG, Biao_2023_VecSet, Biao_2024_Functional, Biao_2024_LaGeM}.
We extract the surface using CGAL’s 3D regular triangulation \cite{boissonnat2000triangulations}, 
which is dual to the power diagram defined by the predicted site positions and weights. 

\subsection{Details for Metric Evaluation}
Following the protocol in \cite{learningconvexdecomp2026}, for concavity evaluation 
we sample $20,000$ points on each surface and $20,000$ points within each solid, 
computing distances to the target triangles or solid. We report the maximum concavity 
across components. Reconstruction error is measured using symmetric surface Chamfer distance 
between the reference mesh and the boolean union of the predicted components, using $20,000$ 
area-uniform samples from each surface. Metrics are computed per shape and then averaged 
over the dataset.

\section{Baseline Implementation Details}
\noindent\textbf{Approximate Convex Decomposition Baselines.} For V-HACD \cite{mamou2016vhacd} we use the implementation
provided by PyBullet \cite{coumans2021}, with a voxel resolution of 1M for all shapes.
For all the optimization-based \cite{mamou2016vhacd, wei2022approximate, fokin2026visacd, shi2026cuacd} and learning-based \cite{learningconvexdecomp2026} 
ACD baselines we use the official implementations. Each of these ACD method takes a user-defined concavity threshold as input which controls decomposition granularity, with finer decompositions generally improving quality at the cost of additional convex components. Following 
\cite{learningconvexdecomp2026}, we manually tune the concavity threshold to get approximately similar level of convex pieces as our method. These pieces are typically in range of around $10$ for VHACD dataset, $14$ for PartObjaverse Dataset and $10$ for Thingi10K dataset and the results 
are shown in \Cref{fig:qual_fixed_budget} and \Cref{tab:fixed-granularity}. We also fix the concavity i.e. we try to set the concavity threshold of the baselines to get approximately similar concavity as our method and report the number of convex pieces produced by each method in \Cref{tab:fixed-concavity}.

\noindent\textbf{Convex Approximate Reconstruction Baselines.} For the 
learning-based reconstruction baselines i.e. CvxNet \cite{deng2020cvxnet} and BspNet \cite{chen2020bsp}, we use the official implementations in our comparisons. 
The training hyperparameter setting were exactly same as in the official implementations. 
For CvxNet-L we fix the number of convex pieces to $50$ following \cite{learningconvexdecomp2026}, whereas we also train 
a CvxNet-S model with $12$ pieces. We show comparison with both the baselines in Table \ref{tab:fixed-granularity}. 
BspNet also is trained with same hyperparameter settings as proposed in the official implementation, however, unlike CvxNet it only 
takes the upper-bound of number of convex pieces as input.

\input{sec/5_application.tex}

\FloatBarrier
\section{Adaptive granularity}
\label{sec:suppl_adaptive_granularity}
\input{fig/granularity/granularity}
As discussed in the main paper, sampling different values of $\Kin$ during training lets a single model control part granularity at test time.
\Cref{fig:granularity} shows PowerCAR outputs for $N{\in}\{4,8,12,16\}$ on two shapes: coarser budgets yield fewer, larger parts, while finer budgets recover more detailed decompositions.

\FloatBarrier
\section{Failure cases, Limitations and Future Work}
Our model struggles with complex thin structures
such as the face scan mesh model shown in \Cref{fig:failure_cases}. 
Usually we get severe gaps in the PowerCAR reconstruction because of which 
we lose the shape coverage. However, our PowerACD mapping does 
try to compensate for this to some extent, however, the pieces often do not have
any meaningful geometry. For future work, we are 
optimistic about extending this work for modelling motion of an object.

\label{sec:suppl_failure_cases}
\input{fig/failure_cases/failure_cases}

\input{fig/supp_qual/supp_qual}

%% file: fig/simulation_env/simulation_env.tex
\begin{figure}[th]
    \centering
    \includegraphics[width=0.6\linewidth]{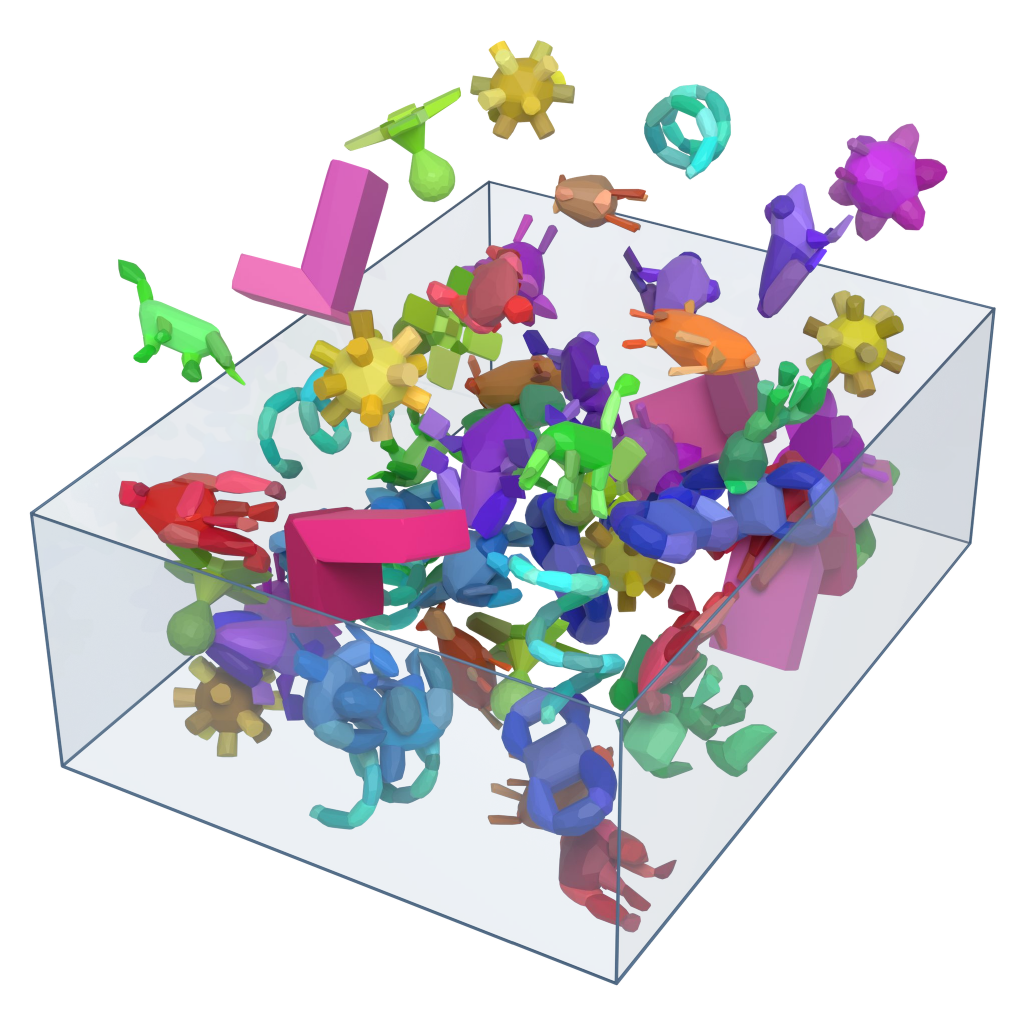}
    \caption{%
        We simulate 60 objects falling from a lattice into a bin with transparent walls, where they collide and pile up.
    }
    \label{fig:\currfilebase}
\end{figure}

%% file: sec/5_application.tex
\section{Physical simulation application}
\label{sec:suppl_application}
\input{tab/simulation-workload}

\input{tab/application-simulation.tex}
PowerCAR's compact convex representation reduces both collision detection time and solver time in a dense scene.
We simulate five copies of each of 12 objects, for a total of 60 objects.
The objects fall into a bin and form a dense pile.
The scene promotes frequent inter-object collisions and places collision detection under heavy load.
Relative to LCD, PowerCAR reduces total step time by a factor of 4.5, collision detection time by a factor of 6.5, and solver time by 19\%~(\cref{tab:application-simulation}).

Fewer convex pieces reduce the number of possible collision pairs, and fewer hull vertices reduce the cost of each collision test.
Newton reports 41\% fewer candidate pairs for PowerCAR relative to LCD~(\cref{tab:simulation-workload}).
Contacts also impose constraints on the equations of motion and contribute to the solver workload.
We collect contact and solver statistics in a separate MuJoCo~\cite{todorov2012mujoco} experiment.
PowerCAR has the fewest contacts and scalar constraints among the four methods.
MuJoCo reports no duplicate contacts for PowerCAR and an average of 17.8 per step for LCD.
PowerCAR also has the lowest $\kappa$ and $\#_{\mathrm{iter}}$ in these MuJoCo runs.

\noindent\textbf{Experimental setup.}
The shapes come from V-HACD, PartObjaverse-Tiny, and Thingi10K.
Each object's convex pieces belong to a single rigid body.
We normalize each original mesh to a unit bounding-box diagonal and align its decompositions to the same coordinate frame.
All methods share the initial poses and the reference meshes' mass, center of mass, and inertia.
We use a time step of $1/480$~s, a friction coefficient of 0.5, and a contact gap of 0.02.
We time 256 parallel copies of the scene on an NVIDIA GeForce RTX 5090.
Newton~\cite{newton2025} uses XPBD~\cite{macklin2016xpbd} with four iterations per step.
The Solve column measures the complete XPBD solver step.
After kernel warmup, each repeat starts from the shared initial state and simulates six seconds.
We average each run's step times over the pile phase from two to six seconds and report the median of the three averages.
For collision accuracy evaluation, all methods use the same object poses from one reference simulation of the original meshes.

\noindent\textbf{Effect of overlap in simulation.}
We compare PowerCAR with LCD~\cite{learningconvexdecomp2026} to examine how overlapping decomposition components affect the simulated motion of predefined fracture segments.
Using Blender's Bullet rigid-body simulator, we release six objects, each with a total mass of $8$~kg, into an identical level tray, treating each decomposition component as an independent rigid fragment.
Both methods use the same initial conditions, collision handling, and solver settings to assess how decomposition geometry affects fragment interactions and settling behavior.
The accompanying supplementary video shows that LCD's overlapping components create initial interpenetrations between collision shapes.
When the fragments are released and collides with the tray, the simulator resolves these interpenetrations through corrective contact responses, which can produce artificial separation and scattering causing the pieces to burst.
PowerCAR's non-overlapping components avoid these interpenetrations, providing a more realistic, cleaner and smooth simulation of the pieces.

%% file: tab/simulation-workload.tex
\begin{table}[th]
    \centering

    \setlength{\tabcolsep}{1pt}
    \renewcommand{\arraystretch}{1.1}
    \resizebox{\linewidth}{!}{%
        \begin{tabular}{@{}c*{8}{c}@{}}
                            & \multicolumn{2}{c}{Geometry}
                            & Detection
                            & \multicolumn{5}{c}{Solver}                                                                \\
            \cmidrule(lr){2-3}\cmidrule(lr){4-4}\cmidrule(l){5-9}
            Method
                            & $\#_{\mathrm{cvx}}\downarrow$
                            & $\#_{\mathrm{vert}}\downarrow$
                            & $\#_{\mathrm{pair}}\downarrow$
                            & $\#_{\mathrm{contact}}\downarrow$
                            & $\#_{\mathrm{dup}}\downarrow$
                            & $\#_{\mathrm{eq}}\downarrow$
                            & $\kappa\downarrow$
                            & $\#_{\mathrm{iter}}\downarrow$                                                            \\
            Unit            & --                                & $10^3$ & $10^3$ & --  & --   & $10^3$ & $10^4$ & --   \\
            \midrule
            CoACD & \rankthree{202} & \ranktwo{72.3} & \ranktwo{4.10} & \rankthree{250} & \rankthree{16.1} & \rankthree{1.00} & \ranktwo{17.4} & \ranktwo{6.11} \\
            CuACD & \ranktwo{192} & \rankplain{85.4} & \rankplain{5.25} & \ranktwo{229} & \ranktwo{9.9} & \ranktwo{0.92} & \rankthree{30.5} & \rankplain{6.83} \\
            LCD & \rankplain{203} & \rankthree{83.7} & \rankthree{4.47} & \rankplain{306} & \rankplain{17.8} & \rankplain{1.22} & \rankplain{55.3} & \rankthree{6.16} \\
            \midrule
            PowerCAR~(ours) & \rankone{141} & \rankone{12.6} & \rankone{2.62} & \rankone{181} & \rankone{0.0} & \rankone{0.72} & \rankone{5.6} & \rankone{5.68} \\
        \end{tabular}%
    }
    \captionof{table}{%
        Computational workload.
        Piece and vertex counts are totals over the 12 distinct input shapes.
        Newton provides the detection-pair counts, and MuJoCo provides the contact and solver statistics.
        Both simulators use a single copy of the scene.
        We count only contacts with a nonpositive signed distance and at least one convex piece.
        For MuJoCo, $\kappa$ is the median primal Hessian condition number, and $\#_{\mathrm{iter}}$ is the mean per-step maximum iteration count across constraint islands.
        We identify near-duplicate contacts within each body pair at a position threshold of 0.01 and a normal-angle threshold of $15^\circ$.
        Each additional convex-piece pair within a contact cluster counts as one duplicate.
        Gold~/silver~/bronze markers denote the best~/second~/third values; tied values share a rank.
    }
    \label{tab:\currfilebase}
\end{table}

%% file: tab/application-simulation.tex
\begin{table}[th]
    \centering

    \setlength{\tabcolsep}{1pt}
    \renewcommand{\arraystretch}{1.1}
    \resizebox{\linewidth}{!}{%
        \begin{tabular}{@{}c*{6}{c}@{}}
                            & \multicolumn{3}{c}{Time $\downarrow$}
                            & \multicolumn{2}{c}{Geometry}
                            & Collision acc. $\uparrow$                                                                                       \\
            \cmidrule(lr){2-4}\cmidrule(lr){5-6}\cmidrule(l){7-7}
            Method          & Detect                                & Solve & Total & CD$\downarrow$ & IoU$\uparrow$ & P / R / F1             \\
            Unit            & ms                                    & ms    & ms    & $10^{-3}$      & \%            & \%                     \\
            \midrule
            CoACD & \ranktwo{27.2} & \rankthree{9.3} & \ranktwo{36.5} & \rankplain{6.84} & \rankplain{82.0} & \rankplain{98.10} / \rankone{100.00} / \rankthree{99.04} \\
            CuACD & \rankplain{87.1} & \ranktwo{9.1} & \rankplain{96.2} & \rankone{4.31} & \rankone{87.8} & \rankone{99.63} / \rankone{100.00} / \rankone{99.81} \\
            LCD & \rankthree{78.7} & \rankthree{9.3} & \rankthree{88.0} & \ranktwo{4.67} & \ranktwo{86.7} & \ranktwo{99.54} / \rankone{100.00} / \ranktwo{99.77} \\
            \midrule
            PowerCAR~(ours) & \rankone{12.1} & \rankone{7.5} & \rankone{19.6} & \rankthree{5.06} & \rankthree{84.5} & \rankthree{98.94} / \rankplain{94.93} / \rankplain{96.89} \\
        \end{tabular}%
    }
    \captionof{table}{%
        Simulation performance.
        Times are milliseconds per step for 256 parallel copies of the scene on the GPU.
        CD is the symmetric mean surface distance between the original mesh and the union of convex pieces.
        IoU measures volumetric agreement between the original mesh and the union of convex pieces.
        We evaluate collision precision, recall, and F1 at common object poses with a distance tolerance of 0.02.
        Gold~/silver~/bronze markers denote the best~/second~/third values; tied values share a rank.
    }
    \label{tab:\currfilebase}
\end{table}

%% file: fig/granularity/granularity.tex
\begin{figure}[t]
    \centering
    \setlength{\tabcolsep}{1.2pt}
    \newcommand{\grancell}[2]{%
      \raisebox{4.2mm}{%
      \begin{overpic}[width=0.188\linewidth,percent]{#1}
        \put(50,-8){\makebox(0,0){\scriptsize\rmfamily #2}}
      \end{overpic}%
      }%
    }
    \begin{tabular}{@{}ccccc@{}}
        \grancell{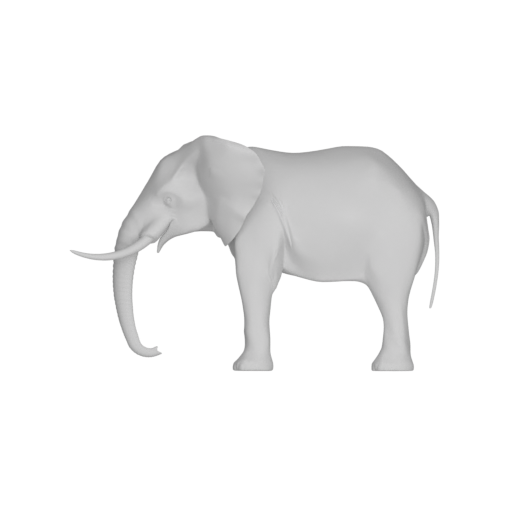}{GT}
        & \grancell{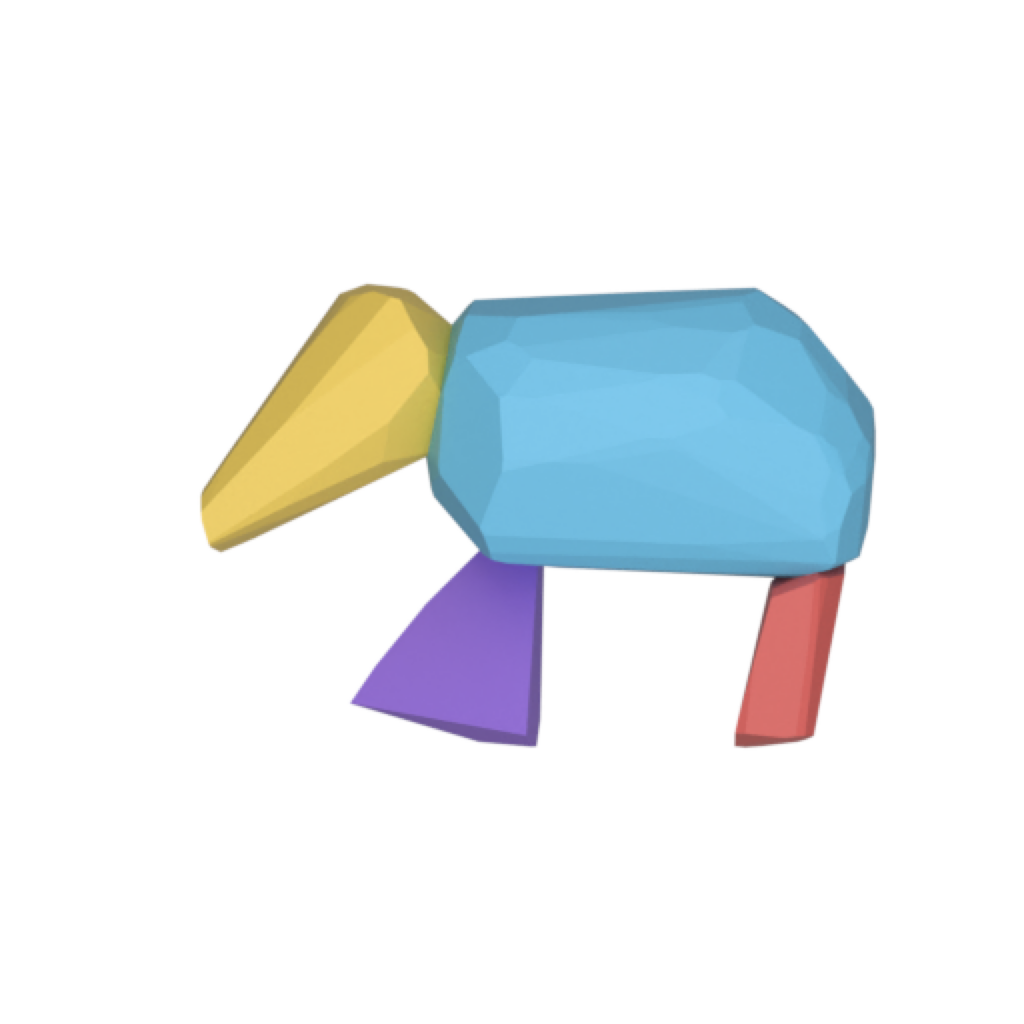}{$N{=}4$}
        & \grancell{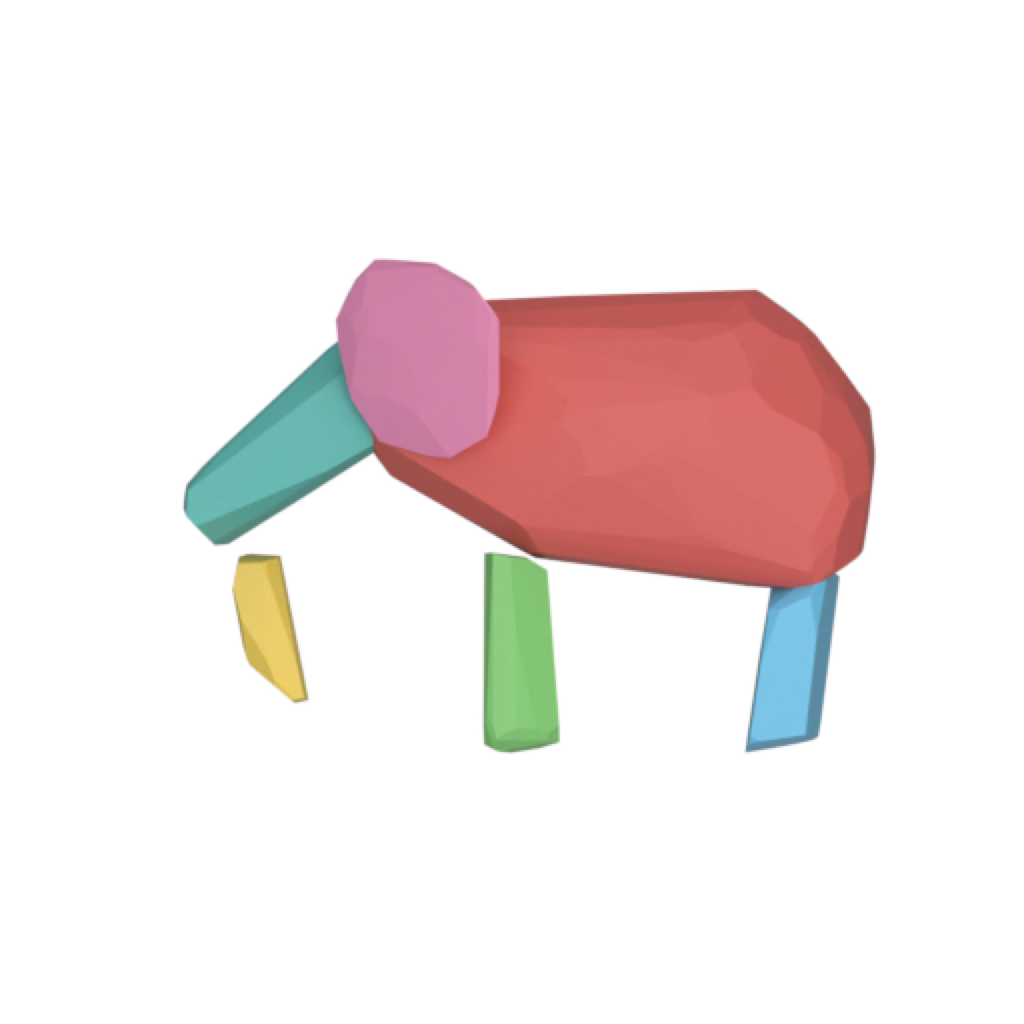}{$N{=}8$}
        & \grancell{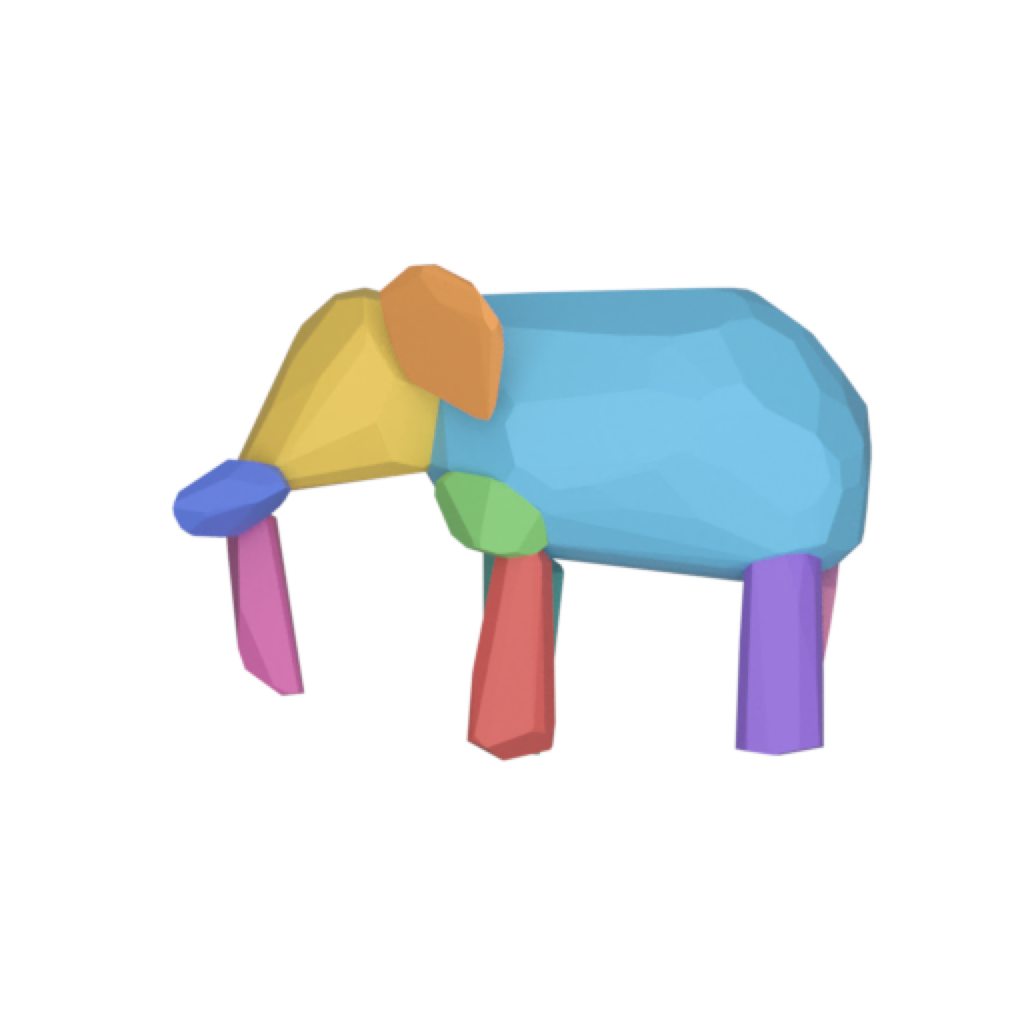}{$N{=}12$}
        & \grancell{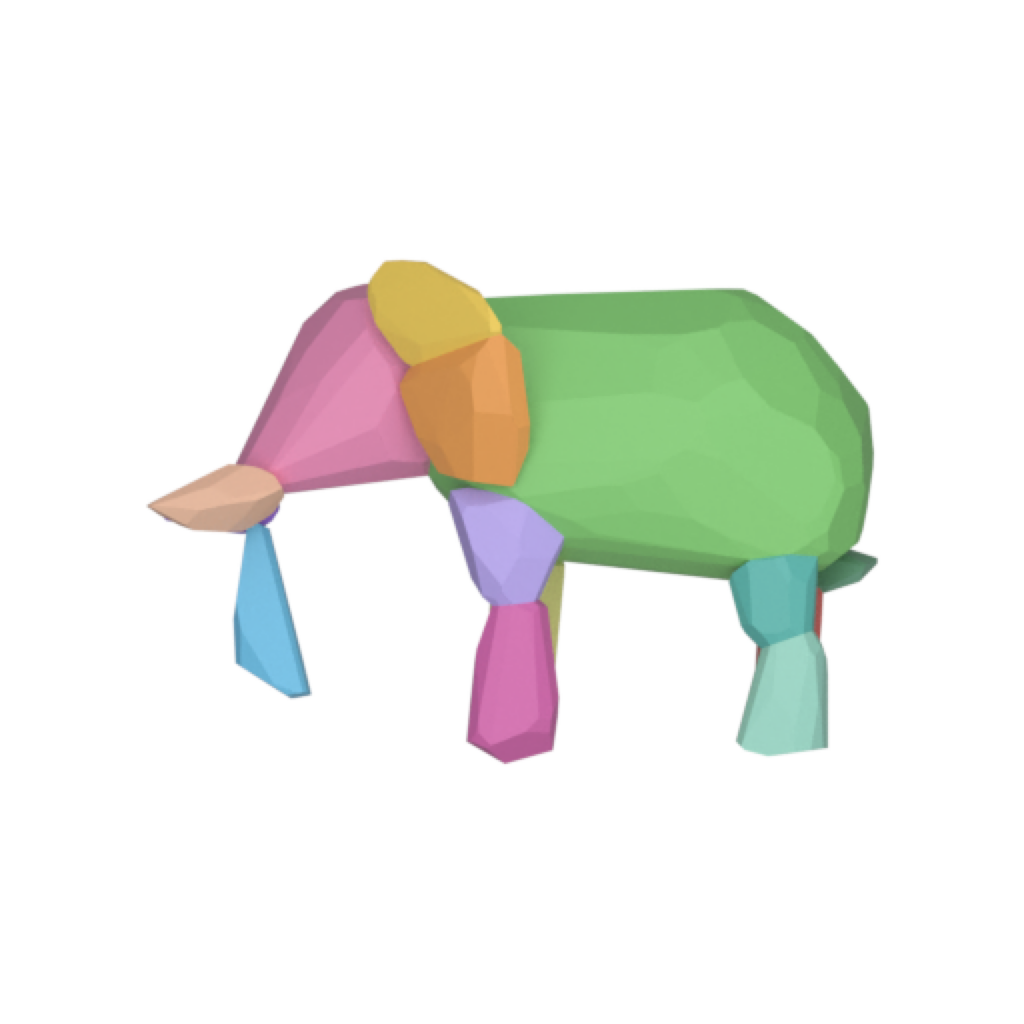}{$N{=}16$}
        \\[1.1em]
        \grancell{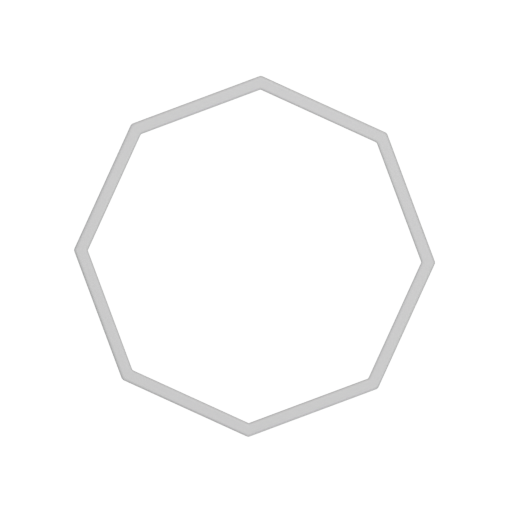}{GT}
        & \grancell{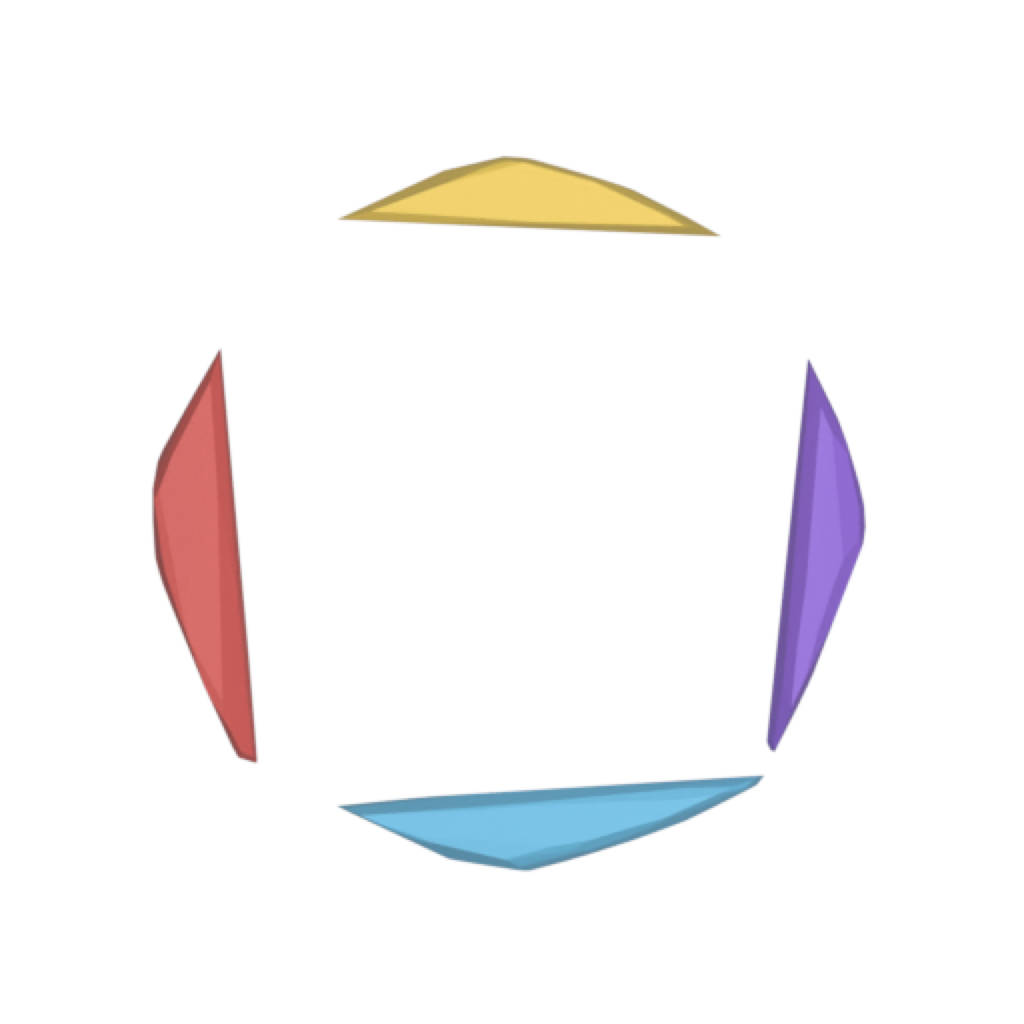}{$N{=}4$}
        & \grancell{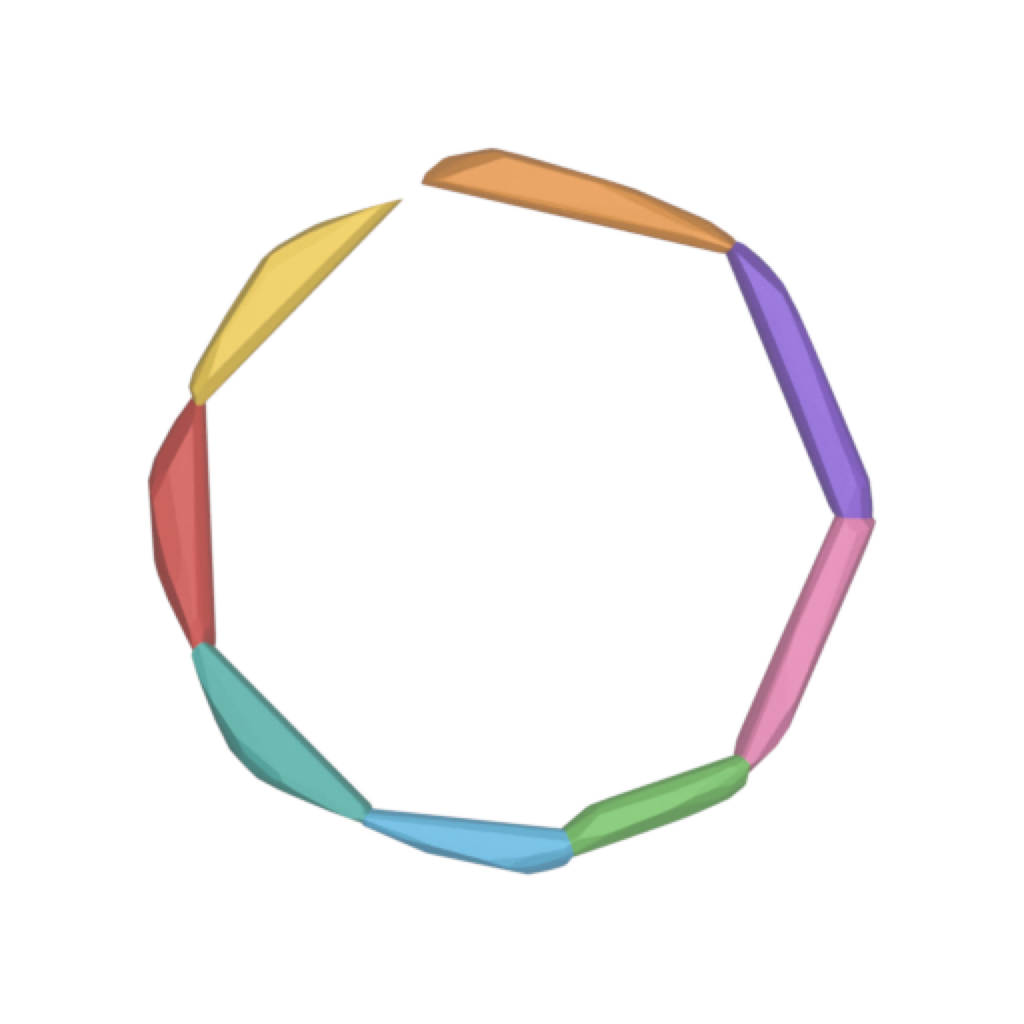}{$N{=}8$}
        & \grancell{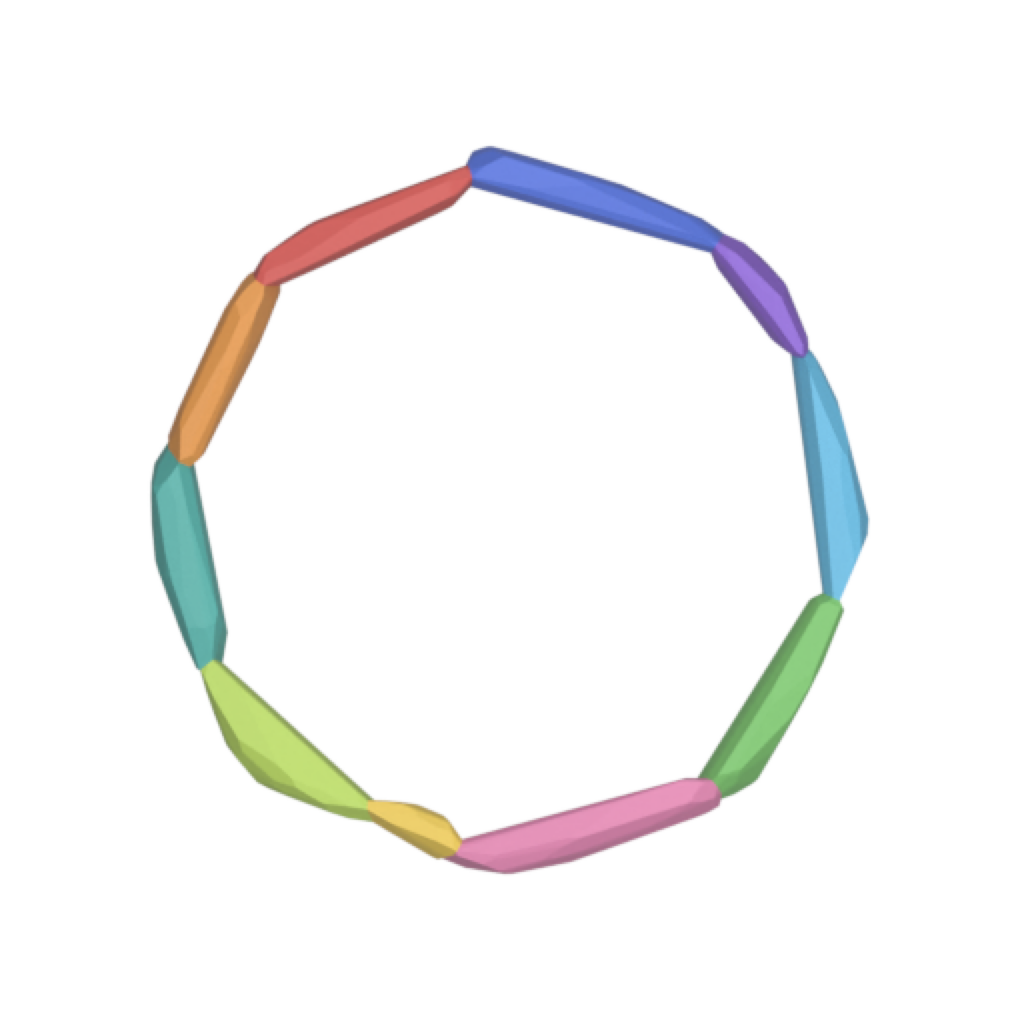}{$N{=}12$}
        & \grancell{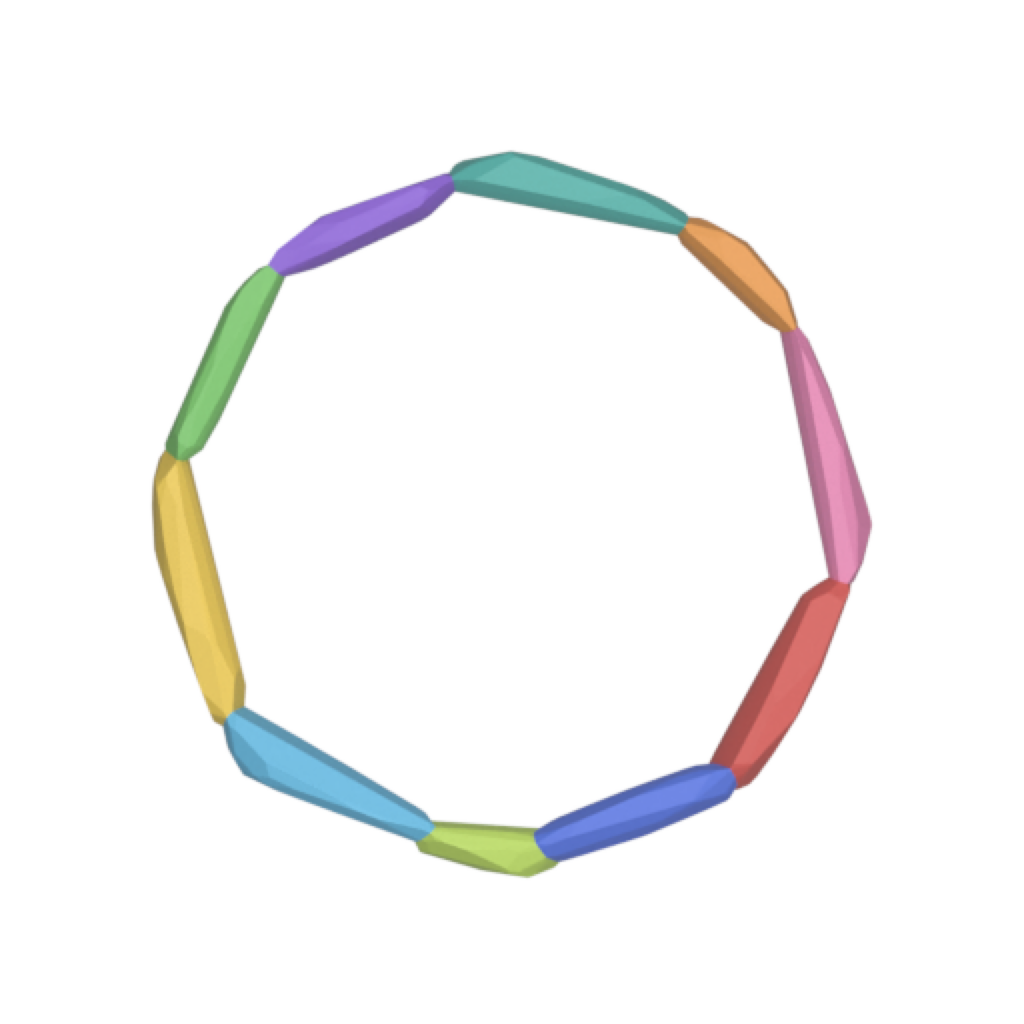}{$N{=}16$}
    \end{tabular}
    \caption{%
    \textbf{Adaptive granularity} --
    Varying the number of interior sites $N$ at inference yields coarser or finer PowerCAR decompositions.
    The first column shows the ground-truth mesh; subsequent columns show outputs for $N{\in}\{4,8,12,16\}$.}
    
    \label{fig:\currfilebase}
\end{figure}

%% file: fig/failure_cases/failure_cases.tex
\begin{figure}[htbp]
    \centering
    \begin{subfigure}[b]{0.32\linewidth}
        \centering
        \includegraphics[width=\linewidth]{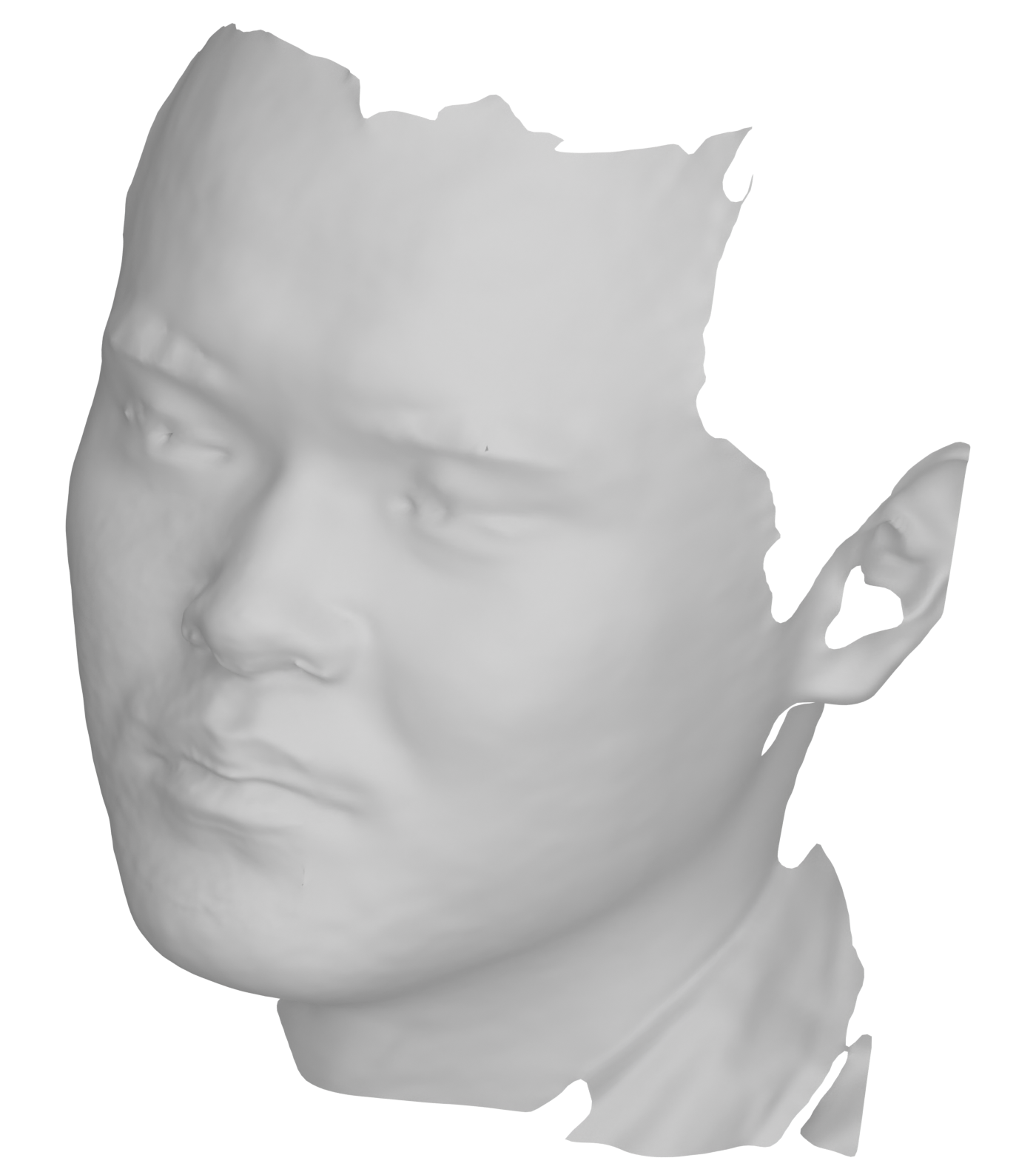}
        \caption{GT mesh}
        \label{fig:failure_gt}
    \end{subfigure}\hfill
    \begin{subfigure}[b]{0.32\linewidth}
        \centering
        \includegraphics[width=\linewidth]{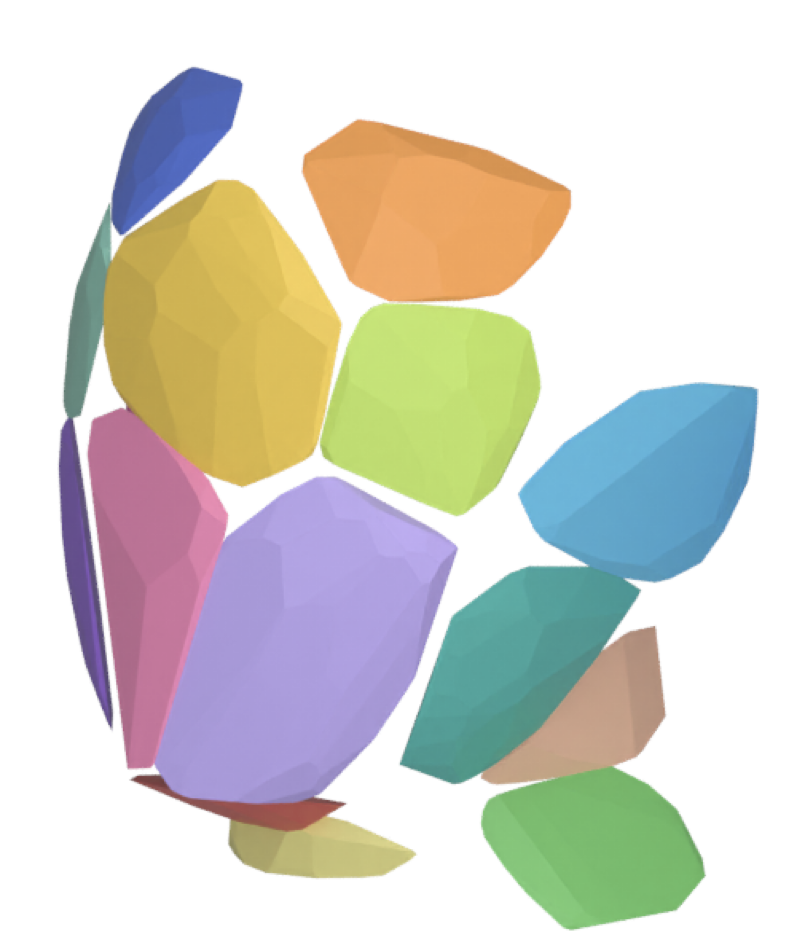}
        \caption{PowerCAR}
        \label{fig:failure_car}
    \end{subfigure}\hfill
    \begin{subfigure}[b]{0.32\linewidth}
        \centering
        \includegraphics[width=\linewidth]{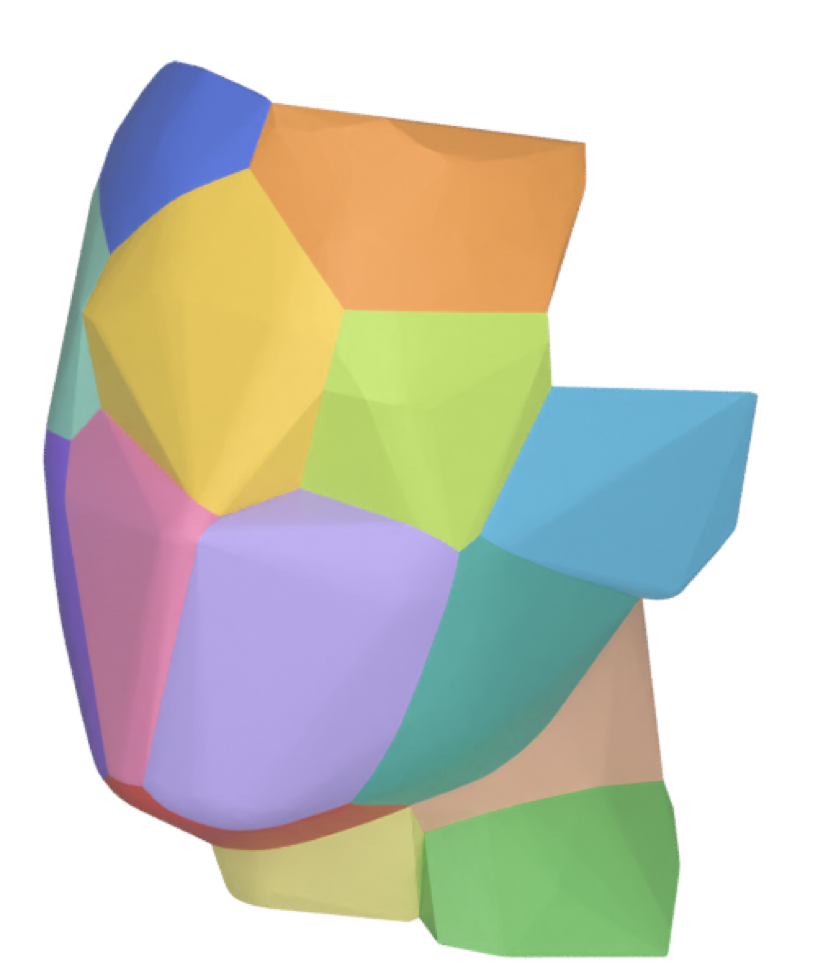}
        \caption{PowerACD}
        \label{fig:failure_acd}
    \end{subfigure}
    \caption{%
        \textbf{Failure case} --
        Ground-truth mesh and the corresponding PowerCAR and PowerACD outputs.
        Colors distinguish individual convex parts.
    }
    \label{fig:\currfilebase}
\end{figure}

%% file: fig/supp_qual/supp_qual.tex
\begin{figure*}[p]
    \centering
    \begin{overpic}[width=\linewidth,height=0.82\textheight,keepaspectratio,percent]{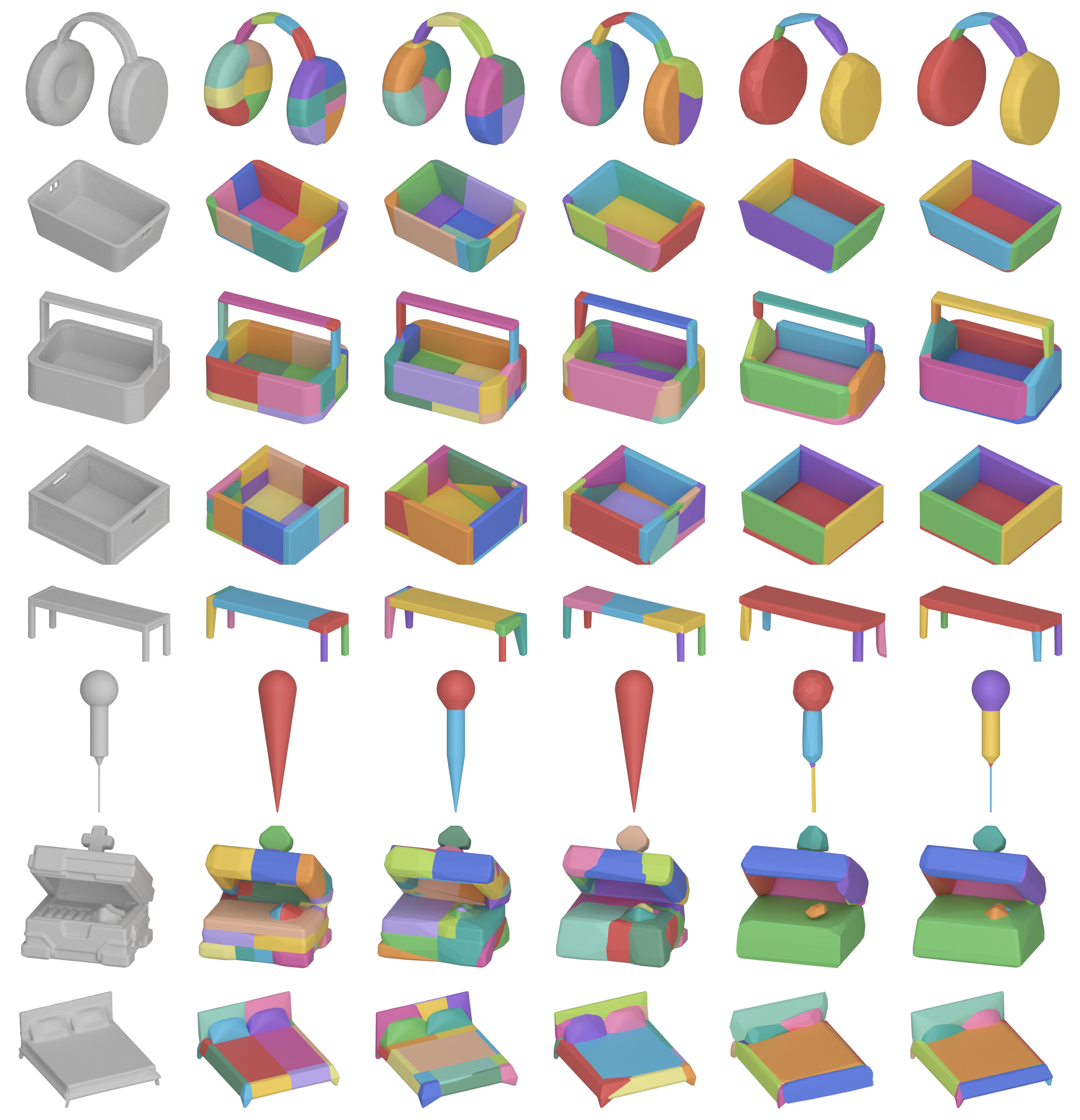}
        \put(8.1,-2){\makebox(0,0){\small Input}}
        \put(24.5,-2){\makebox(0,0){\small CoACD}}
        \put(41.0,-2){\makebox(0,0){\small CuACD}}
        \put(57.5,-2){\makebox(0,0){\small LCD}}
        \put(74.0,-2){\makebox(0,0){\small PowerCAR}}
        \put(90.5,-2){\makebox(0,0){\small PowerACD}}
    \end{overpic}
    \par\bigskip
    \caption{\textbf{Additional qualitative comparisons} --
    From left to right: Input, CoACD, CuACD, LCD, PowerCAR, and PowerACD.
    }
    \label{fig:\currfilebase}
\end{figure*}

\input{fig/supp_qual/supp_qual_2}

%% file: fig/supp_qual/supp_qual_2.tex
\begin{figure*}[p]
    \centering
    \begin{overpic}[width=\linewidth,height=0.82\textheight,keepaspectratio,percent]{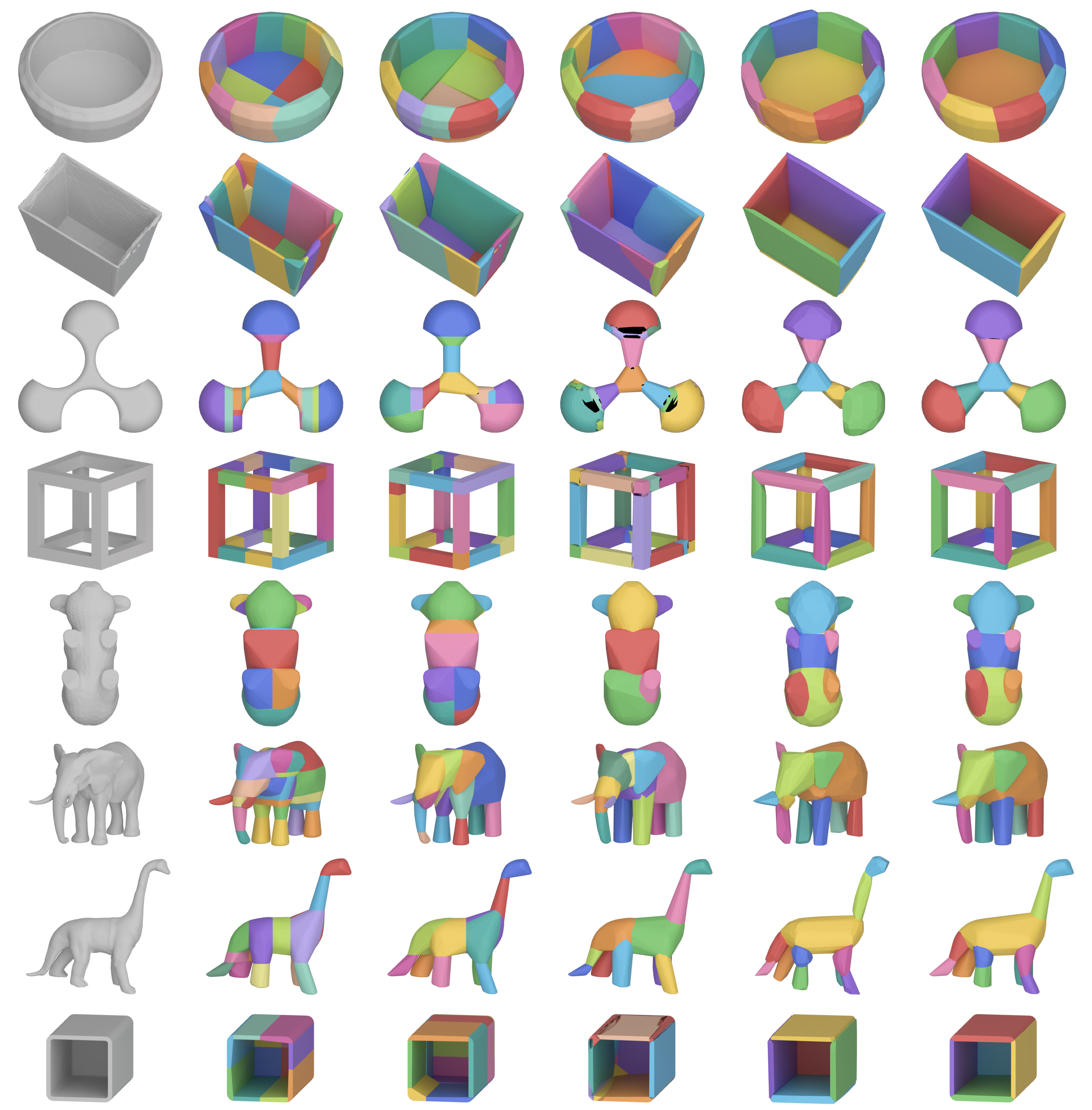}
        \put(8.1,-2){\makebox(0,0){\small Input}}
        \put(24.5,-2){\makebox(0,0){\small CoACD}}
        \put(41.0,-2){\makebox(0,0){\small CuACD}}
        \put(57.5,-2){\makebox(0,0){\small LCD}}
        \put(74.0,-2){\makebox(0,0){\small PowerCAR}}
        \put(90.5,-2){\makebox(0,0){\small PowerACD}}
    \end{overpic}
    \par\bigskip
    \caption{\textbf{Additional qualitative comparisons (continued)} --
    From left to right: Input, CoACD, CuACD, LCD, PowerCAR, and PowerACD.
    }
    \label{fig:\currfilebase}
\end{figure*}